%% file: Long.tex
\documentclass[letterpaper]{article}
\usepackage[preprint]{aaai2027}
\usepackage[hyphens]{url}
\usepackage{graphicx}
\usepackage{natbib}
\usepackage{caption}
\usepackage{booktabs}
\usepackage{multirow}
\usepackage{amsmath}
\usepackage{amssymb}
\usepackage{algorithm}
\usepackage{algorithmic}
\usepackage{colortbl}
\usepackage{nameref}
\definecolor{lightskyblue}{RGB}{200,235,250}
\definecolor{graytext}{gray}{0.37}

\title{LACONIC: Scaling Up Pathology Visual-Language Pretraining Data with Numerous Images and Limited Captions}
\author{
    Hanlin Long\textsuperscript{\rm 1},
    Zhao Chen\textsuperscript{\rm 1},
    Caleb Chen Cao\textsuperscript{\rm 2},
    Lei Chen\textsuperscript{\rm 1,\rm 2}\corresponding
}
\affiliations{
    \textsuperscript{\rm 1}The Hong Kong University of Science and Technology (Guangzhou), Guangzhou 511453, China\\
    \textsuperscript{\rm 2}The Hong Kong University of Science and Technology, Hong Kong, China\\
    hlong883@connect.hkust-gz.edu.cn, chenzhao@hkust-gz.edu.cn,\\
    caochen.hkust@gmail.com, leichen@cse.ust.hk
}

\begin{document}
\maketitle

\begin{abstract}
Pathology Vision-Language Models (VLMs) are limited by the scarcity of high-quality image--caption pairs. Similarity-based pseudo-labeling transfers captions to unlabeled images, but visual proximity does not always reflect pathological semantics: visually distinct images can share semantics, while visually similar images can have inconsistent descriptions.
We address this mismatch with LACONIC, or Low-frequency grAph-induced CanONIcal CLIP. Frozen visual features define a high-affinity graph for each batch, and the graph's retained low-frequency structure regularizes CLIP training on large unlabeled image collections.
Placonic, trained with publicly available 871K captioned and 221M unlabeled images, achieves the best average performance among comparable-size pathology CLIP models over 17 zero-shot evaluation settings from 16 datasets, spanning Field-of-View and Whole Slide Image levels.
Using the Placonic encoder, we train a Vision-Language Large Model (VLLM) whose overall accuracy across the tested PathMMU benchmarks matches the reported human specialists' level.
\end{abstract}

\begin{links}
    \link{Code and Extended Version}{https://laconic-model.github.io}
\end{links}

\section{Introduction}
\label{sec:intro}
Pathology Vision-Language Models (VLMs) support transfer across computational pathology tasks~\cite{lu_visual-language_2024,xiang_visionlanguage_2025}. Generic vision-language pretraining (VLP) frameworks such as CLIP~\cite{pmlr-v139-radford21a} learn from paired samples at scale, but high-quality pathology image--text pairs remain scarce relative to unlabeled images. The shortage of paired data leaves most available pathology images unused by conventional pre-training.

Pseudo-labels can come from caption generation, discriminative classification, or similarity-based transfer. Generative methods such as PathGen~\cite{sun_pathgen-16m_2024} synthesize a caption for each image. S-CLIP~\cite{NEURIPS2023_c06f7889} and SemiCLIP~\cite{gan2025semisupervised} avoid that inference cost but use a fixed output vocabulary that may omit fine-grained pathology concepts.
\emph{Similarity-based pseudo-labeling} transfers existing captions through visual retrieval without running a caption generator. Prior pathology applications use retrieval for comparatively limited data augmentation, as in Quilt~\cite{ikezogwo_quilt-1m_2023}.

Retrieval assumes that visual similarity reflects semantic consistency. Pathology images violate this assumption in two ways: (1) \textbf{macro-level fragmentation}, where visually distinct images share pathological semantics, and (2) \textbf{micro-level oscillation}, where visually similar images receive inconsistent descriptions.
Retrieval errors accumulate as the unlabeled pool grows, and pairwise visual similarity alone cannot represent higher-order relations. Scaling retrieval-based supervision therefore requires a way to limit unreliable relations.

\begin{figure}[t]
  \centering
  \includegraphics[width=\columnwidth]{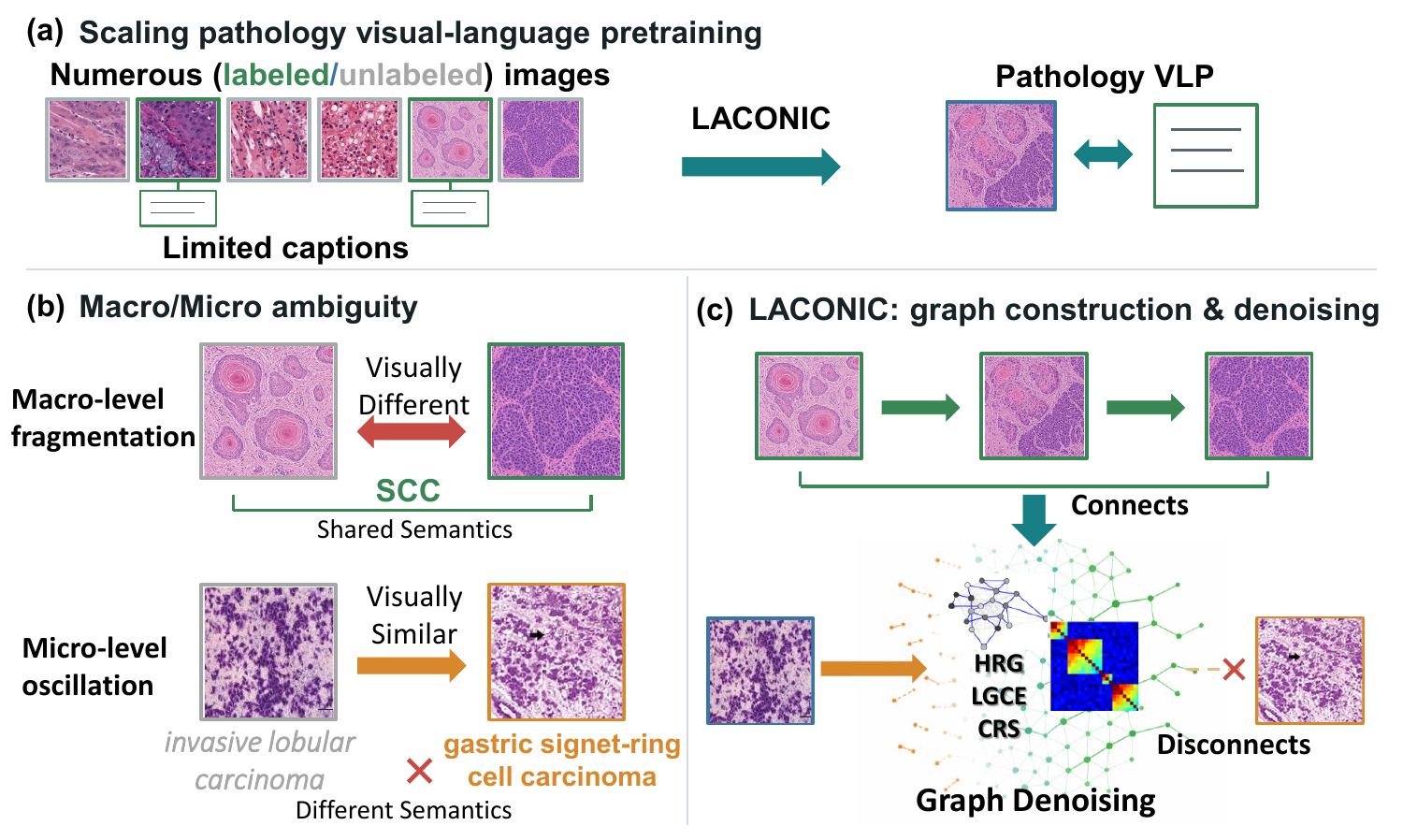}
  \caption{Motivation for LACONIC. (a) Scale pathology visual-language pretraining with numerous images but limited captions. (b) Naive retrieval fails under macro-level fragmentation (shared semantics, dissimilar appearance) and micro-level oscillation (similar appearance, conflicting semantics). (c) LACONIC denoises a visual graph to recover stable relational supervision from noisy pseudo-pairs.}
  \label{fig:motivation}
\end{figure}

We propose LACONIC (Low-frequency grAph-induced CanONIcal CLIP), which represents each retrieval-augmented mini-batch as a graph signal.
Affinities from frozen, precomputed features define a batch-local relational target. High-affinity pruning removes low-confidence negative relations; morphologically distinct samples are linked only when a path of retained edges connects them. Low-frequency filtering then suppresses local variation before the target regularizes the learned intra-modal similarities.

LACONIC enables pre-training with 221 million unlabeled images. The resulting Placonic models achieve the best average zero-shot performance among comparable-size models over 17 evaluation settings from 16 datasets spanning both Field-of-View (FOV) and Whole Slide Image (WSI) levels.
\begin{itemize}
\item We formulate noisy pseudo-caption alignment as graph-signal reconstruction and derive LACONIC, which uses low-frequency components of a similarity graph to reduce structural noise in pseudo supervision.

\item Across six measured data scales, performance increases approximately linearly with log data volume. Placonic achieves the best average zero-shot performance among comparable-size models over 17 FOV- and WSI-level evaluation settings from 16 datasets.

\item We integrate our encoder into a vision-language large model whose accuracy exceeds the reported human reference on the PathMMU subsets.
\end{itemize}

\section{Related Works}
\label{sec:relatedworks}

\paragraph{Contrastive Image-Language Pre-training.}
CLIP~\cite{pmlr-v139-radford21a,xu2024demystifying} aligns images and text in a joint space, enabling strong zero-shot transfer. Large-scale variants further improve generalization but depend on abundant aligned pairs, which are scarce in specialized domains.

\paragraph{Pathology CLIPs.}
Pathology VLP models learn from curated, generated, or paired image and text data~\cite{Lu_2023_CVPR,huang_visuallanguage_2023,ikezogwo_quilt-1m_2023,Seyfioglu_2024_CVPR,lu_visual-language_2024,sun_pathgen-16m_2024,xiang_visionlanguage_2025}. Vision-only foundation models like Virchow~\cite{vorontsov2024virchow} and UNI~\cite{chen2024uni} cannot do zero-shot VL tasks, which requires paired image and text encoders. PRISM, TITAN, and PathAlign~\cite{shaikovski2024prism,ding2025titan,ahmed2024pathalign} learn WSI--report alignment; their training granularity and released interfaces are incompatible with a common ROI-level CLIP evaluation. MR-PLIP~\cite{Albastaki_2025_CVPR}, CPLIP~\cite{Javed_2024_CVPR} generates descriptions with external pathology VLM, but its released resources omit the checkpoint.
CLIPath~\cite{Lai_2023_ICCV} do supervised domain adaptation with labeled images.
PathCLIP~\cite{zheng2025benchmarking} and MR-PHE~\cite{rahaman2025mrphe} address evaluation or inference rather than VLP training.

\paragraph{Semi-Supervised Learning.}
SSL exploits unlabeled data in classification~\cite{yang2023asurvey} and segmentation~\cite{Mai2024RankMatch,Hoyer2024SemiVL}. BLIP and PathGen~\cite{pmlr-v202-li23q,sun_pathgen-16m_2024} call an external generator for each unlabeled image, changing both supervision and compute budget at 221M scale. S-CLIP and SemiCLIP~\cite{NEURIPS2023_c06f7889,gan2025semisupervised} use keywords that miss fine-grained pathology concepts. MedCLIP~\cite{wang2022medclip} requires image labels.
Retrieval transfer~\cite{ikezogwo_quilt-1m_2023} avoids fixed classes but retains the visual--semantic mismatch addressed here.

\paragraph{Graph Denoising.}
Batch-local graph denoising includes spectral/Laplacian filters~\cite{shuman2013emerging}, diffusion~\cite{gasteiger2019diffusion}, and iterative smoothing~\cite{raguet2018cut,liu2021elastic}. Learned graph methods like Pro-GNN, ID-MixGCL and GADC~\cite{jin2020graph,zhang2023id,liu2024gadc} need persistent graph structures to learn, which are unavailable during CLIP batches.

\section{Methodology}
\label{sec:method}

\begin{figure*}[t]
  \centering
  \begin{minipage}[t]{0.49\textwidth}
    \centering
    \includegraphics[width=\linewidth]{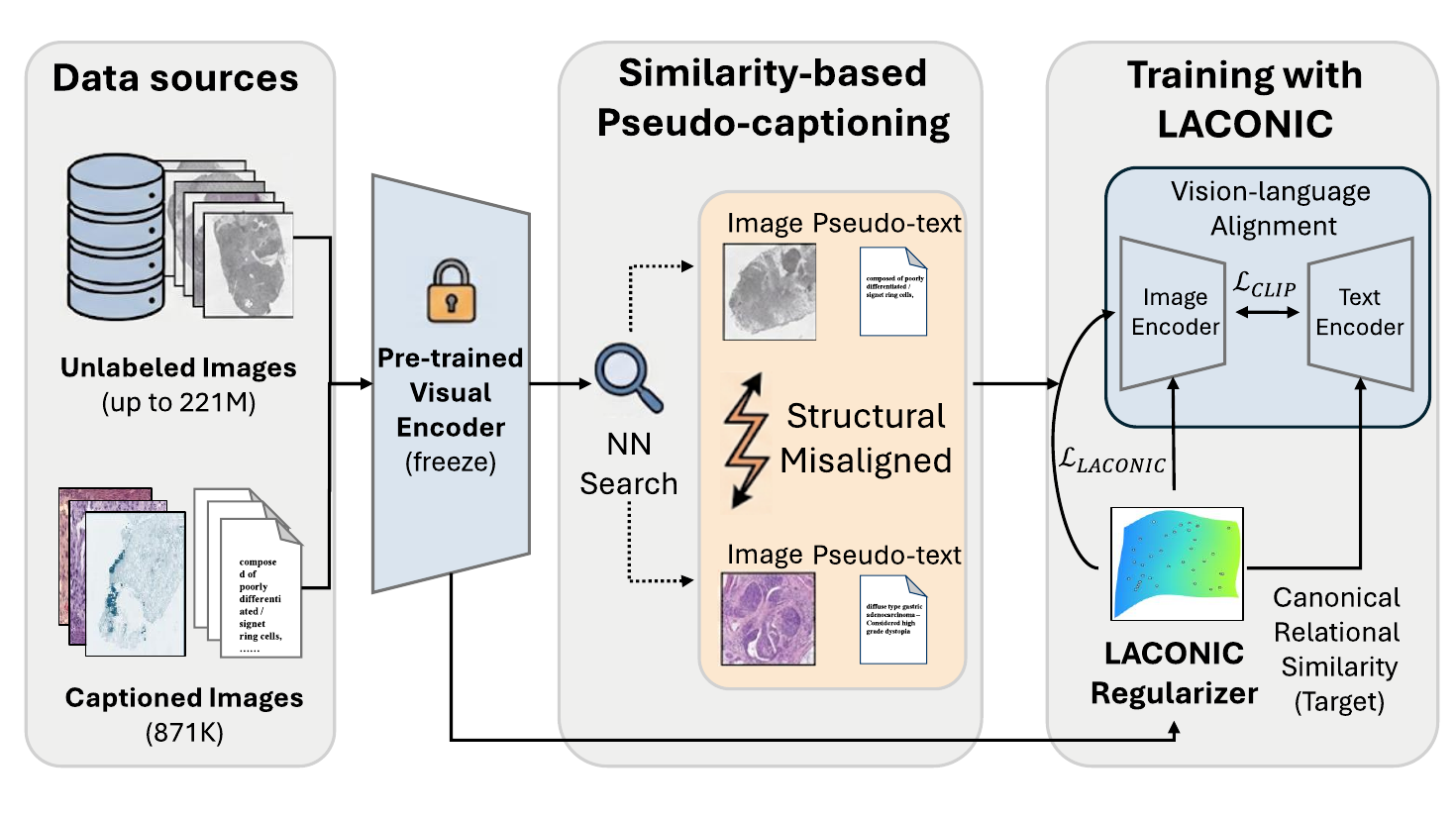}
    \par\textbf{(a) Overall framework}
  \end{minipage}
  \hfill
  \begin{minipage}[t]{0.49\textwidth}
    \centering
    \includegraphics[width=\linewidth]{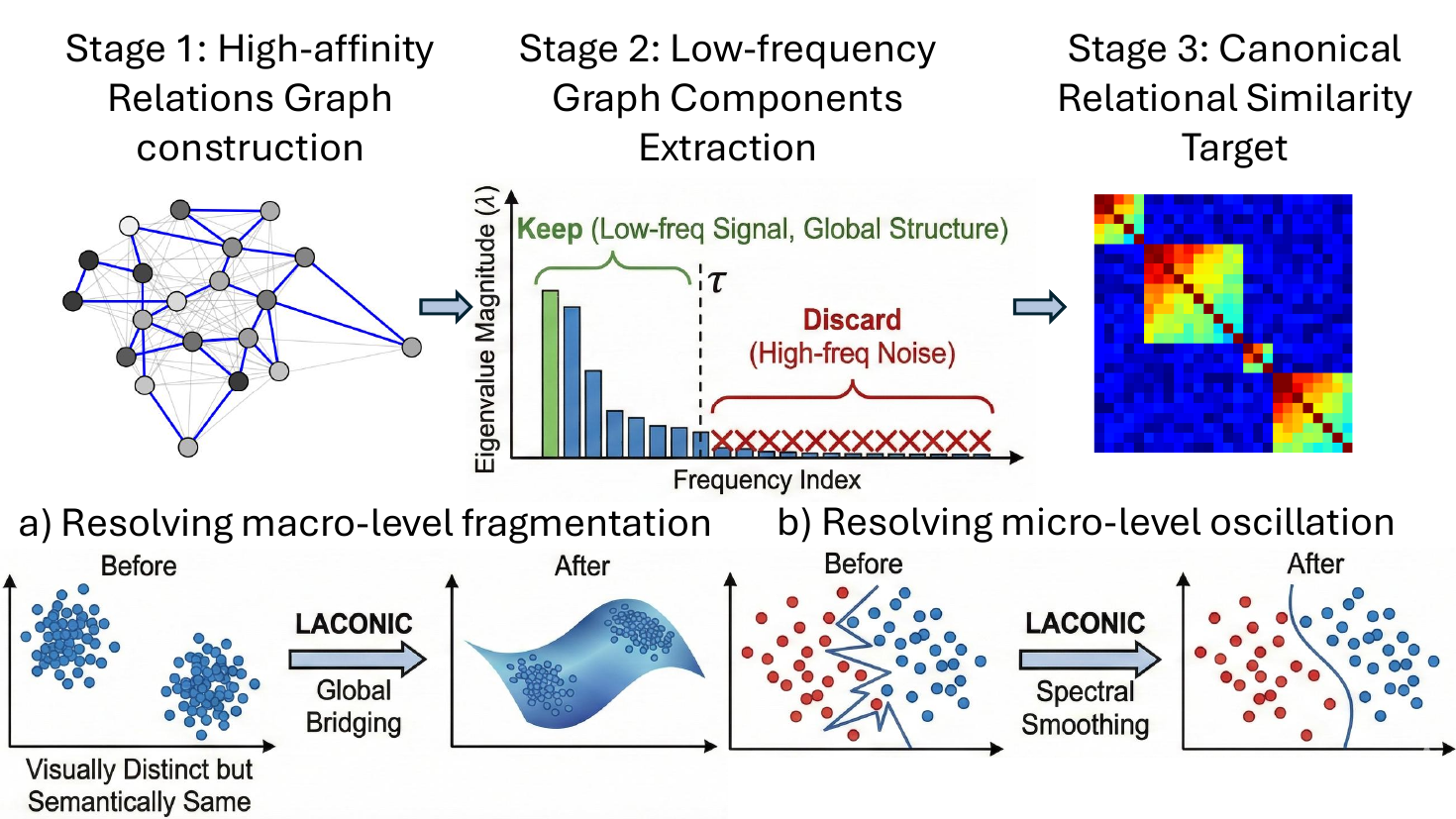}
    \par\textbf{(b) Graph-denoising mechanism}
  \end{minipage}
  \caption{The LACONIC framework and mechanism. (a) A frozen visual encoder transfers captions from the anchor set to unlabeled images; cached visual affinities construct a Canonical Relational Similarity (CRS) target that regularizes the trainable image and text encoders alongside the standard CLIP objective. (b) LACONIC builds a High-affinity Relations Graph (HRG), retains its low-frequency graph components, and converts them into CRS. High-affinity pruning avoids unreliable negative relations between visually distinct samples, while spectral filtering suppresses local relational oscillations.}
  \label{fig:overview}
\end{figure*}

LACONIC models two forms of visual-semantic misalignment with a High-affinity Relations Graph (HRG). The low-frequency HRG subspace defines the Canonical Relational Similarity (CRS) used to regularize CLIP training.

\subsection{Problem Setup}
\label{sec:problem_setup}

Let $\mathcal{D}_a = \{(I_i, T_i)\}_{i=1}^{N_a}$ denote a small, high-quality \emph{anchor set}, and let $\mathcal{D}_u = \{I_j\}_{j=1}^{N_u}$ denote a large set of unlabeled images. Each image in $\mathcal{D}_u$ is assigned pseudo-text by retrieving $k_{\mathrm{cap}}$ visually similar samples from $\mathcal{D}_a$ and aggregating their captions; the retrieval and aggregation procedure is detailed under Framework Validation. We use $T_i$ to denote either an original anchor caption or the pseudo-text assigned to an unlabeled image.

Training uses global mini-batches $\mathcal{B}=\{(I_i,T_i)\}_{i=1}^{N}$ sampled uniformly over images from $\mathcal{D}_a\cup\mathcal{D}_u$, without stratifying anchor and unlabeled samples; a batch may therefore contain only unlabeled images. Let $\mathbf{X}^{\mathrm{ret}}\in\mathbb{R}^{N\times d}$ denote the frozen retrieval embeddings, where $\mathbf{x}^{\mathrm{ret}}_i=f_{\mathrm{ret}}(I_i)$ and $f_{\mathrm{ret}}$ is the UNI2-h retrieval encoder specified under Framework Validation. UNI2-h features are computed once before training and indexed by the sampled global batch. The observed visual similarity matrix $\mathbf{S}\in\mathbb{R}^{N\times N}$ is
\begin{equation}
S_{ij} = \frac{(\mathbf{x}^{\mathrm{ret}}_i)^\top \mathbf{x}^{\mathrm{ret}}_j}{\|\mathbf{x}^{\mathrm{ret}}_i\|\,\|\mathbf{x}^{\mathrm{ret}}_j\|}.
\end{equation}
At every optimization step, HRG and CRS are rebuilt from the current batch's cached features. Target construction uses stop-gradient through $\mathbf{S}$, graph construction, eigendecomposition, and CRS.

For exposition, consider a latent semantic affinity matrix $\mathbf{S}^*$, where $S^*_{ij}=1$ when samples $i$ and $j$ share pathological semantics and $S^*_{ij}=0$ otherwise. Visual-semantic misalignment manifests as two relational artifacts. \textbf{Macro-level fragmentation} describes semantically related samples with low visual similarity:
\begin{equation}
\mathcal{E}_{\mathrm{frag}}
= \{(i,j)\mid S_{ij}<\tau_{\mathrm{low}}\ \land\ S^*_{ij}=1\}.
\end{equation}
Pairs in $\mathcal{E}_{\mathrm{frag}}$ can be incorrectly treated as negative evidence, fragmenting the learned semantic space. \textbf{Micro-level oscillation} describes visually similar samples with inconsistent semantics:
\begin{equation}
\mathcal{E}_{\mathrm{osc}}
= \{(i,j)\mid S_{ij}>\tau_{\mathrm{high}}\ \land\ S^*_{ij}=0\}.
\end{equation}
Pairs in $\mathcal{E}_{\mathrm{osc}}$ introduce high-frequency variation into the relational structure.

The latent $\mathbf{S}^*$ is unavailable for unlabeled images and cannot supervise training. HRG removes low-confidence visual relations from the regularization target, so distant pairs in $\mathcal{E}_{\mathrm{frag}}$ are not assigned reliable negative relations. A distant pair acquires an indirect relation only when retained high-affinity edges form a path between its endpoints; pairs without such a path remain unconnected. For $\mathcal{E}_{\mathrm{osc}}$, LGCE retains low-frequency structure and reduces inconsistent local pseudo-supervision. The resulting CRS encourages shared neighborhoods without separating visually similar samples according to unreliable fine-grained textual differences in the current batch.

\subsection{High-Affinity Relations Graph Construction}
\label{sec:hrg}

We construct HRG as a directed global-batch $k$-nearest-neighbor graph $\mathcal{G}_{\mathrm{H}}=(\mathcal{V},\mathcal{E},\mathbf{A})$. Let $\mathcal{N}_k(i)$ denote the $k$ most similar samples to node $i$ in the global mini-batch under $\mathbf{S}$, excluding $i$ itself. The directed HRG affinity matrix is
\begin{equation}
A_{ij} =
\begin{cases}
S_{ij}, & j\in\mathcal{N}_k(i),\\
0, & \text{otherwise}.
\end{cases}
\end{equation}
Each node has $k$ outgoing edges and hence a nonzero out-degree. Negative similarities remain unclipped; their small values keep them outside the top-$k$ neighborhoods in our batches. HRG outputs the sparse affinity operator consumed by LGCE, while the frozen-feature retrieval pipeline assigns pseudo-captions before graph construction.

\subsection{Low-Frequency Graph-Induced Canonical Supervision}
\label{sec:logics}

We project HRG into the spectral domain and retain the graph's low-frequency structure as an intra-modal regularization target.

\paragraph{Spectral graph formulation.}
HRG is directed, while the orthogonal spectral decomposition requires a symmetric operator. We form the symmetrized affinity
\begin{equation}
\mathbf{W}=\frac{1}{2}(\mathbf{A}+\mathbf{A}^{\top}),
\end{equation}
The symmetrized matrix preserves every selected high-affinity relation and provides undirected support for spectral analysis. Let $\mathbf{D}=\operatorname{Diag}(\mathbf{W}\mathbf{1})$ be the degree matrix. The normalized adjacency and graph Laplacian are
\begin{equation}
\mathbf{M}=\mathbf{D}^{-\frac{1}{2}}\mathbf{W}\mathbf{D}^{-\frac{1}{2}},
\qquad
\mathbf{L}=\mathbf{I}-\mathbf{M}.
\end{equation}
For a spectral representation $\mathbf{U}\in\mathbb{R}^{N\times r}$, its Dirichlet energy is $\mathcal{E}(\mathbf{U})=\operatorname{tr}(\mathbf{U}^{\top}\mathbf{L}\mathbf{U})$. Low energy encourages nodes connected by large affinities to have similar spectral coordinates.

\paragraph{Low-frequency projector construction.}
\label{sec:lgce}
Low-frequency Graph Components Extraction (LGCE) selects the spectral basis. For a fixed rank $r$, the basis solves
\begin{equation}
\label{eq:opt_problem}
\min_{\mathbf{U}\in\mathbb{R}^{N\times r}}
\operatorname{tr}(\mathbf{U}^{\top}\mathbf{L}\mathbf{U})
\quad\text{s.t.}\quad
\mathbf{U}^{\top}\mathbf{U}=\mathbf{I}_r.
\end{equation}
By the Rayleigh--Ritz theorem, the solution contains the eigenvectors associated with the $r$ smallest eigenvalues of $\mathbf{L}$, equivalently the $r$ largest eigenvalues of $\mathbf{M}$. Let
\begin{equation}
\mathbf{M}=\mathbf{\Phi}\mathbf{\Lambda}\mathbf{\Phi}^{\top},
\qquad
\lambda_1\geq\lambda_2\geq\cdots\geq\lambda_N.
\end{equation}
Here, $\mathbf{\Phi}=[\boldsymbol{\phi}_1,\ldots,\boldsymbol{\phi}_N]$ is the orthogonal matrix whose columns are the eigenvectors of $\mathbf{M}$, and $\mathbf{\Lambda}=\operatorname{Diag}(\lambda_1,\ldots,\lambda_N)$ contains their corresponding eigenvalues. The associated Laplacian frequencies are $\mu_i=1-\lambda_i$, so the signed ordering above is exactly $\mu_1\leq\cdots\leq\mu_N$.

LGCE uses $\tau$ to choose a batch-adaptive rank $m$: the smallest low-frequency prefix whose cumulative eigenvalue magnitude reaches a fraction $\tau$ of the nuclear norm of $\mathbf{M}$:
\begin{equation}
\label{eq:spectral_budget}
m=\min\left\{k\ \middle|
\frac{\sum_{i=1}^{k}|\lambda_i|}
     {\sum_{j=1}^{N}|\lambda_j|}\geq\tau
\right\}.
\end{equation}
where nuclear-norm normalization makes the budget comparable across batches with different spectral scales. The absolute values determine magnitude coverage but leave the signed mode ordering unchanged. Hence $\mathbf{U}_m=\mathbf{\Phi}_{:,1:m}\in\mathbb{R}^{N\times m}$ contains the first $m$ Laplacian eigenvectors and applies a hard cutoff at $\mu_m$. Negative adjacency eigenvalues affect the batch-local rank through normalization but cannot precede a lower-frequency mode. Accordingly, Equation~\ref{eq:spectral_budget} defines a batch-normalized adaptive cutoff. We test its robustness through $\tau$ sensitivity and alternative-filter controls.

\begin{figure*}[t]
  \centering
  \includegraphics[width=0.95\textwidth]{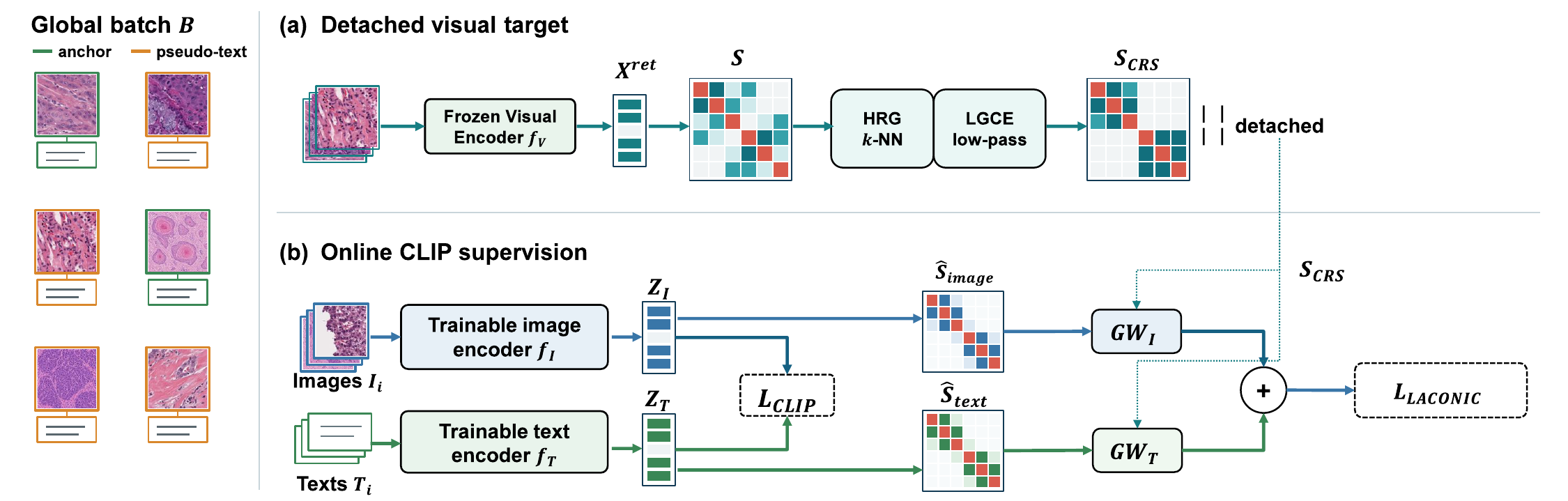}
  \caption{Detailed LACONIC training objective. The illustrated global batch contains anchor and pseudo-captioned pairs. (a) Cached embeddings from the frozen visual encoder produce $\mathbf{S}$; HRG construction and LGCE low-pass filtering yield the detached canonical target $\mathbf{S}_{\mathrm{CRS}}$. (b) The trainable image and text encoders optimize $\mathcal{L}_{\mathrm{CLIP}}$ and produce $\hat{\mathbf{S}}_{\mathrm{image}}$ and $\hat{\mathbf{S}}_{\mathrm{text}}$. Entropic GW aligns both online relational geometries with $\mathbf{S}_{\mathrm{CRS}}$, and the two terms sum to $\mathcal{L}_{\mathrm{LACONIC}}$.}
  \label{fig:training_objective}
\end{figure*}

\paragraph{Canonical relational similarity.}
\label{sec:crs}
Let $\mathbf{Q}=\mathbf{U}_m\mathbf{U}_m^{\top}$ and $\mathbf{R}=\operatorname{Diag}(\operatorname{diag}(\mathbf{Q}))$. We define the Canonical Relational Similarity (CRS) as the row-wise cosine similarity in the retained spectral subspace:
\begin{equation}
\mathbf{S}_{\mathrm{CRS}}
=\mathbf{R}^{-\frac{1}{2}}\mathbf{Q}\mathbf{R}^{-\frac{1}{2}}.
\end{equation}
CRS provides a canonical relational target constructed entirely from visual affinities. Compared with the raw affinity $\mathbf{A}$, CRS assigns similarity through higher-order paths within the retained spectral subspace. Algorithm~\ref{alg:logics} in the appendix gives the complete procedure.

\subsection{CLIP with LACONIC Regularization}
\label{sec:clip-lac}

LACONIC combines standard cross-modal CLIP training with auxiliary intra-modal relational supervision, as detailed in Figure~\ref{fig:training_objective}. Unlike the cached $\mathbf{X}^{\mathrm{ret}}$, $\mathbf{z}_i^{\mathrm{image}}$ and $\mathbf{z}_i^{\mathrm{text}}$ are computed online by the trainable CLIP encoders from paired inputs $(I_i,T_i)$.

For each modality $q\in\{\mathrm{image},\mathrm{text}\}$, the current intra-modal similarity is
\begin{equation}
\hat{S}_{q,ij}
=\frac{(\mathbf{z}_i^q)^{\top}\mathbf{z}_j^q}
       {\|\mathbf{z}_i^q\|\,\|\mathbf{z}_j^q\|}.
\end{equation}
Every image in the mixed batch has an original or retrieved text $T_i$, so the trainable encoders produce separate $\hat{\mathbf{S}}_{\mathrm{image}}$ and $\hat{\mathbf{S}}_{\mathrm{text}}$. A single visually derived $\mathbf{S}_{\mathrm{CRS}}$ supervises both modalities. CRS depends only on cached visual affinities; retrieved text affects the online text similarity but not the target.

We compare two relational matrices using entropic Gromov--Wasserstein (GW) distance. Let $\mathbf{a}=\mathbf{b}=\frac{1}{N}\mathbf{1}$ and
\begin{equation}
\Pi(\mathbf{a},\mathbf{b})
=\{\mathbf{P}\geq0\mid\mathbf{P}\mathbf{1}=\mathbf{a},\
\mathbf{P}^{\top}\mathbf{1}=\mathbf{b}\}.
\end{equation}
For $\mathbf{C},\mathbf{C}'\in\mathbb{R}^{N\times N}$, we use
\begin{equation}
\label{eq:entropic_gw}
\begin{aligned}
\mathrm{GW}_{\varepsilon}(\mathbf{C},\mathbf{C}')
&=\min_{\mathbf{P}\in\Pi(\mathbf{a},\mathbf{b})}\mathcal{J}(\mathbf{P}),\\
\mathcal{J}(\mathbf{P})
&=\sum_{i,j,k,l}(C_{ij}-C'_{kl})^2P_{ik}P_{jl}
-\varepsilon H(\mathbf{P}).
\end{aligned}
\end{equation}
where $H(\mathbf{P})=-\sum_{i,k}P_{ik}\log P_{ik}$. Separability of the squared loss reduces the fourth-order GW contraction to $N\times N$ matrix products, eliminating the $N^4$ cost tensor. Five Sinkhorn iterations approximate each entropic transport update. Under this formulation, the free GW plan allocates mass according to batch-level geometry, while $\mathcal{L}_{\mathrm{CLIP}}$ preserves paired image--text identities. This separates relational alignment from sample correspondence. Our MSE ablation tests the alternative of enforcing same-index correspondence directly in the relational loss.

The LACONIC regularizer is
\begin{align}
\label{eq:gw_logics_loss}
\mathcal{L}_{\mathrm{LACONIC}}
= {} & \mathrm{GW}_{\varepsilon}
(\hat{\mathbf{S}}_{\mathrm{image}},\mathbf{S}_{\mathrm{CRS}}) \nonumber\\
&+\mathrm{GW}_{\varepsilon}
(\hat{\mathbf{S}}_{\mathrm{text}},\mathbf{S}_{\mathrm{CRS}}),
\end{align}
and the final objective is
\begin{equation}
\mathcal{L}
=\mathcal{L}_{\mathrm{CLIP}}
+\lambda\mathcal{L}_{\mathrm{LACONIC}},
\end{equation}
where $\lambda$ controls the contribution of relational regularization; its sensitivity is reported in the ablation study.

\section{Results}
We evaluate the framework and its annotation efficiency before scaling training to 221M unlabeled images. At full scale, we compare Placonic with published pathology CLIPs, then report the VLM and ablation results.

\subsection{Framework Validation}
\label{sec:experiments}

\paragraph{Dataset.}
Training uses captioned image--text pairs and uncaptioned images. The anchor sources are Quilt-1M~\cite{ikezogwo_quilt-1m_2023}, which contains 1.17M pathology image--text pairs, and PathCap~\cite{sun_pathasst_2024}, which contains 221K pairs.
We filter both sources by CONCH score to remove low-quality pairs and retain 871,337 image--text pairs as $\mathcal{D}_a$.

For $\mathcal{D}_u$, we process 28,518 TCGA WSIs~\cite{ChangThe2013}. TRIDENT~\cite{zhang2025standardizing} extracts $256\times256$ tissue patches at 20$\times$, 10$\times$, and magnifications below 10$\times$, yielding 221,306,890 unlabeled patches.

\paragraph{Baselines.}
We compare LACONIC with five baseline strategies. Every method uses the 871K image--text pairs in $\mathcal{D}_a$; semi-supervised methods also use the same 8,644,800-patch $\mathcal{D}_u$ sampled from the 221M-patch pool.

(1) \textbf{ITP} (Image-Text Pairs): Standard CLIP trained exclusively on $\mathcal{D}_a$.

(2) \textbf{S-CLIP} \& (3) \textbf{SemiCLIP:} Both methods use $\mathcal{D}_a$ and $\mathcal{D}_u$. Their published configurations set equal numbers of anchor and unlabeled samples per batch and use YAKE!~\cite{campos_2018_yake} to extract the 300 most frequent caption keywords as classifier labels. We copy the vocabulary size and method-specific hyperparameters from the original protocols without tuning them on our datasets.

(4) \& (5) \textbf{PC} (Pseudo Captions): PC extends ITP by assigning retrieval-based pseudo-captions to $\mathcal{D}_u$. For each unlabeled patch, we retrieve the top-32 nearest neighbors from $\mathcal{D}_a$ using cached UNI2-h~\cite{chen2024uni} features, then concatenate and truncate their captions to CLIP's 77-token context length. The same frozen features define $f_{\mathrm{ret}}$ and the batch affinities used by HRG and CRS. \textbf{PC-HL} (Hard Label)~\cite{lee2013pseudo} treats pseudo-pairs as ground truth, whereas \textbf{PC-SL} (Soft Label)~\cite{Assran_2021_ICCV} uses soft targets.

\paragraph{Pseudo-caption quality.}
We provide representative pseudo-captions at retrieval ranks 1, 11, and 31 in Appendix Figure~\ref{fig:caption_quality}. These examples show that higher-ranked retrievals yield captions more closely related to the unlabeled query, while captions near the end of the top-32 set retain partial pathological relevance. Two pathologists further evaluated 6,400 pseudo-caption pairs from 200 randomly sampled patches: 62.14\% were fully relevant, 25.63\% were partially relevant or received discordant judgments, and 12.23\% were irrelevant, incorrect, or uninformative. This audit evaluates retrieval quality at the patch--caption level; the appendix gives the examples, protocol, and category definitions (Appendix Table~\ref{tab:pseudo_caption_human_eval}).

\paragraph{Implementation details.}
All models are initialized with OpenAI CLIP/B-16~\cite{pmlr-v139-radford21a} and trained for 15 epochs using 8 Nvidia Ada Lovelace GPUs with 80GB VRAM each; every method that consumes unlabeled images receives the identical unlabeled subset. We set the global batch size to 4,096 (512 per GPU) and $lr=10^{-5}$. For $N=4{,}096$, each batch-local $N\times N$ matrix contains 16.8M elements; our factorized GW solver avoids the $N^4$ tensor and uses $\varepsilon=0.05$ with five Sinkhorn iterations.
For LACONIC, we set $k_{HRG}=5$, $\tau=0.8$, and $\lambda=1$. At a fixed image count and batch size, LACONIC has nearly identical training throughput to standard CLIP. \emph{\nameref{app:training_efficiency}} in the appendix gives the GW computation (Appendix Equation~\ref{eq:gw_factorization}) and the remaining optimization, sampling, and full-scale run details.

\paragraph{Evaluation protocols.}
We evaluate zero-shot classification on PatchCamelyon~\cite{veeling_2018_rotation} and SkinCancer~\cite{kriegsmann_2022_skin}, which respectively test binary metastasis recognition and 16-class skin pathology recognition. We report balanced accuracy (bAcc) to account for class imbalance, following CONCH~\cite{lu_visual-language_2024}. Prompt ensembling uses the complete set of CONCH-style templates to be released with the project code, and each checkpoint is evaluated once on the complete test split without test-time resampling.

\paragraph{Results.} \label{sec:exp_val}
Table~\ref{tab:8m_exp} shows that both retrieval-based PC controls outperform ITP, S-CLIP, and SemiCLIP on average. The transferred captions retain information absent from the fixed keyword vocabulary. LACONIC improves the average over PC-HL and PC-SL by another 3.6 and 3.2 points, respectively, isolating the gain from relational regularization beyond caption retrieval.

\begin{table}
  \centering
  \small
  \setlength{\tabcolsep}{1mm}
  \begin{tabular}{@{}lccc@{}}
    \toprule
    Task & SkinCancer & PatchCam & Average \\ \midrule
    ITP & 38.5 & 65.0 & 51.8 \\
    S-CLIP & 48.7 (+10.2) & 59.6 (-5.4) & 54.2 (+2.4) \\
    SemiCLIP & 52.2 (+13.7) & 66.3 (+1.3) & 59.3 (+7.5) \\
    PC-HL & 63.8 (+25.3) & 68.5 (+3.5) & 66.2 (+14.4) \\
    PC-SL & 62.4 (+23.9) & 70.7 (+5.7) & 66.6 (+14.8) \\ \midrule
    \textbf{LACONIC} & \textbf{66.8} (+28.3) & \textbf{72.7} (+7.7) & \textbf{69.8} (+18.0) \\ \bottomrule
  \end{tabular}
  \caption{Zero-shot classification with prompt ensembling, comparing LACONIC with the baselines in bAcc\%. \textbf{Bold} indicates the best performance.}
  \label{tab:8m_exp}
\end{table}

\begin{figure}[t]
  \centering
  \includegraphics[width=\columnwidth]{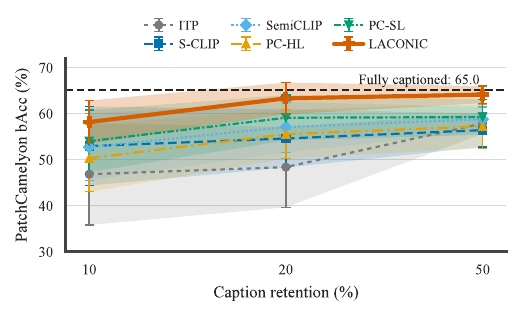}
  \caption{Annotation efficiency on PatchCamelyon over five random caption-retention splits. Points show mean bAcc; error bars and shaded bands show sample standard deviation. The dashed line marks the fully captioned reference.}
  \label{fig:annotation_efficiency}
\end{figure}

\paragraph{Annotation efficiency validation.}
To evaluate annotation efficiency, we retain captions for the anchor subset $\mathcal{D}_a$ and remove captions from all remaining pairs to form $\mathcal{D}_u$. This split keeps the 871K-image pool fixed, and each anchor ratio is evaluated over five random splits.
Each run uses the same hyperparameters and training epochs.
Figure~\ref{fig:annotation_efficiency} shows that LACONIC has the highest mean at every ratio. With 20\% of captions retained, it reaches $63.3\pm 3.4$ bAcc, 1.7 points below the full-anchor result of 65.0 and 4.2 points above the strongest baseline. At 50\%, LACONIC reaches $64.1\pm 1.9$, within one point of the full-anchor result. Appendix Table~\ref{tab:annotation_efficiency_runs} reports every run.

\begin{table*}[t]
  \centering
  \small
  \setlength{\tabcolsep}{3.2pt}
  \begin{tabular}{@{}lccccccccccccc@{}}
    \toprule
    & \multicolumn{5}{c}{In-Domain} & \multicolumn{7}{c}{Out-of-Distribution} & \\
    \cmidrule(lr){2-6} \cmidrule(lr){7-13}
    Model & C100K & CMSI & RCell & Osteo & UT & SICAP & BACH & SkinCa & Datbx & PCam & CoPath & BRACS & Avg. \\
    \midrule
    \multicolumn{14}{l}{\textit{CLIP/ViT-B models}} \\
    PLIP & 67.4 & 49.1 & 37.8 & 39.1 & 18.1 & 29.7 & 41.2 & 40.2 & 37.6 & 54.6 & 80.7 & 32.9 & 44.0 \\
    Quilt & 59.7 & \underline{50.4} & \underline{38.8} & 30.2 & 23.8 & 25.9 & 41.2 & 43.0 & 37.6 & 61.5 & 75.4 & 22.4 & 42.5 \\
    KEP & 63.2 & 49.1 & 35.1 & 48.4 & 27.1 & 49.5 & \underline{67.0} & 52.7 & \textbf{43.5} & \underline{68.4} & 78.9 & 34.0 & 51.4 \\
    CONCH & \underline{78.6} & 48.0 & 27.2 & \underline{65.1} & \underline{51.1} & \underline{59.3} & \textbf{70.3} & \underline{59.8} & \underline{43.1} & \textbf{72.3} & \underline{87.0} & \underline{38.5} & \underline{58.4} \\
    Placonic-B & \textbf{80.0} & \textbf{52.0} & \textbf{39.7} & \textbf{69.3} & \textbf{58.7} & \textbf{60.1} & 66.0 & \textbf{77.6} & 39.2 & 67.7 & \textbf{91.1} & \textbf{52.0} & \textbf{62.8} \\
    \midrule
    \multicolumn{14}{l}{\textit{CLIP/ViT-L models}} \\
    PathGen-L & 75.8 & \underline{51.3} & 31.9 & \textbf{64.6} & 48.8 & 55.7 & \textbf{75.3} & 70.4 & 38.9 & \textbf{82.2} & 85.7 & 28.1 & 59.1 \\
    MUSK & 80.1 & 48.9 & 30.9 & 50.4 & 42.1 & \textbf{63.7} & 67.8 & \textbf{74.8} & \underline{40.7} & 70.5 & 85.6 & 42.9 & 58.2 \\
    KEEP & \underline{85.8} & 50.1 & \underline{42.4} & 62.2 & \underline{50.7} & 40.2 & 66.5 & \underline{72.0} & 36.3 & 76.1 & \underline{86.1} & \underline{46.2} & \underline{59.6} \\
    Placonic-L & \textbf{86.1} & \textbf{56.6} & \textbf{53.0} & \underline{63.0} & \textbf{51.6} & \underline{59.9} & \underline{74.3} & 67.0 & \textbf{44.0} & \underline{76.3} & \textbf{86.3} & \textbf{50.3} & \textbf{64.0} \\
    \midrule
    \multicolumn{14}{l}{\textit{Substantially larger models}} \\
    Concept & 69.6 & 50.2 & 41.7 & 71.0 & 29.3 & 62.4 & 58.3 & 52.2 & 41.4 & 72.8 & 84.1 & 31.4 & 55.4 \\
    CPath & 83.1 & 50.5 & 46.2 & 59.6 & 66.0 & 66.5 & 67.5 & 79.0 & 56.4 & 88.0 & 95.2 & 36.1 & 66.2 \\
    \bottomrule
  \end{tabular}
  \caption{FOV-level zero-shot bAcc (\%) for Placonic and published pathology CLIP models, grouped by model size. TCGA-derived and non-TCGA tasks are reported as in-domain and OOD, respectively. Group best and runner-up results are \textbf{bold} and \underline{underlined}.}
  \label{tab:scaling}
\end{table*}

\subsection{Placonic: Scaling LACONIC}
\label{sec:scaling}
For the full-scale runs, we train CLIP/ViT-B-16 and ViT-L-14 with all 221M patches as $\mathcal{D}_u$ and the 871K pairs as $\mathcal{D}_a$, using the framework-validation hyperparameters and OpenAI initialization. The resulting models are Placonic-B and Placonic-L.

\paragraph{Zero-shot performances.}

\begin{table}[t]
  \centering
  \small
  \setlength{\tabcolsep}{4pt}
  \begin{tabular}{@{}lcccccc@{}}
    \toprule
    Model & COAD & RCC & BRCA & LUNG & BRACS & Avg. \\
    \midrule
    \multicolumn{7}{l}{\textit{CLIP/ViT-B models}} \\
    PLIP & 63.9 & 69.8 & 39.3 & \textbf{65.0} & 32.5 & 54.1 \\
    Quilt & 50.6 & 37.6 & 57.7 & 59.9 & 33.4 & 47.8 \\
    KEP & 48.2 & 72.2 & 34.6 & 56.9 & 38.0 & 50.0 \\
    CONCH & 42.7 & 48.7 & 63.7 & 54.9 & 27.7 & 47.5 \\
    Placonic-B & \textbf{67.4} & \textbf{79.2} & \textbf{47.3} & 60.0 & \textbf{38.6} & \textbf{58.5} \\
    \midrule
    \multicolumn{7}{l}{\textit{CLIP/ViT-L models}} \\
    PathGen-L & 56.6 & 80.0 & 69.6 & 83.2 & 31.3 & 64.1 \\
    MUSK & 49.8 & \textbf{96.5} & 63.3 & \textbf{91.1} & 33.7 & 66.9 \\
    Placonic-L & \textbf{66.1} & 90.3 & \textbf{69.7} & 86.8 & \textbf{34.9} & \textbf{69.6} \\
    \midrule
    \multicolumn{7}{l}{\textit{Substantially larger models}} \\
    Concept & 73.5 & 71.9 & 70.7 & 75.3 & 27.7 & 63.8 \\
    CPath & 73.0 & 82.9 & 65.2 & 90.1 & 30.1 & 68.3 \\
    \bottomrule
  \end{tabular}
  \caption{WSI-level zero-shot bAcc (\%) for Placonic and published pathology CLIP models. COAD, RCC, BRCA, and LUNG are TCGA-derived in-domain tasks; BRACS is OOD. Group best results are \textbf{bold}.}
  \label{tab:scaling_wsi}
\end{table}

\begin{table*}[t]
  \centering
  \small
  \setlength{\tabcolsep}{4pt}
  \begin{tabular}{lcccccccc}
    \toprule
    \multirow{2}{*}{Models} & \multicolumn{2}{c}{Pubmed} & \multicolumn{2}{c}{EduContent} & \multicolumn{2}{c}{Atlas} & \multicolumn{2}{c}{Overall} \\
    \cmidrule(lr){2-3} \cmidrule(lr){4-5} \cmidrule(lr){6-7} \cmidrule(lr){8-9}
    & Tiny (281) & All (3068) & Tiny (255) & All (1938) & Tiny (208) & All (1007) & Tiny (744) & All (6013) \\
    \midrule
    Human specialists & \textbf{72.9} & - & \textbf{69.0} & - & \textbf{68.3} & - & \textbf{70.3} & - \\
    \midrule
    \multicolumn{9}{l}{\textit{General domain visual LLMs}} \\
    LLaVA-1.5-13B & 44.5 & 41.0 & 34.1 & 39.4 & 47.1 & 44.3 & 41.7 & 41.0 \\
    Qwen-VL-MAX & 53.0 & 50.9 & 52.2 & 47.9 & 51.4 & 49.8 & 52.3 & 49.7 \\
    Gemini Pro Vision & 43.8 & 44.9 & 43.5 & 43.7 & 49.5 & 49.4 & 45.3 & 45.3 \\
    Qwen3-VL-8B & 54.5 & 47.6 & 51.0 & 48.8 & 52.4 & 52.0 & 52.7 & 48.7 \\
    GPT-4V-1106 & 59.4 & 53.5 & 60.4 & 53.6 & 48.1 & 52.8 & 56.6 & 53.4 \\
    Qwen3-VL-32B & 65.1 & 60.3 & 62.0 & 57.8 & 58.7 & 59.1 & 62.2 & 59.3 \\
    \midrule
    \multicolumn{9}{l}{\textit{Medical domain visual LLMs}} \\
    LLaVA-Med & 28.5 & 27.7 & 22.7 & 27.2 & 22.6 & 30.7 & 24.9 & 28.0 \\
    Quilt-LLaVA & 47.3 & 42.6 & 51.8 & 45.3 & 46.2 & 42.7 & 48.5 & 43.5 \\
    PathGen-LLaVA & 60.1 & 60.1 & 60.8 & 60.7 & 63.5 & 64.9 & 61.3 & 61.1 \\
    CPath-Omni & \textbf{74.0} & \underline{69.9} & \underline{69.8} & \underline{70.6} & \underline{65.9} & \underline{70.6} & \underline{70.3} & \underline{70.2} \\
    Placonic-VLM & \underline{71.5} & \textbf{70.2} & \textbf{75.7} & \textbf{71.1} & \textbf{84.6} & \textbf{78.4} & \textbf{76.6} & \textbf{71.9} \\
    \bottomrule
  \end{tabular}
  \caption{PathMMU system-level accuracy (\%). Human references are available only for Tiny subsets and are not compared with All-subset results. Group best and runner-up model results are \textbf{bold} and \underline{underlined}.}
  \label{tab:pathmmu}
\end{table*}

\begin{table}
  \centering
  \small
  \setlength{\tabcolsep}{1mm}
  \begin{tabular}{@{}lccc@{}}
    \toprule
    Task & SkinCancer & PatchCam & Average \\ \midrule
    LACONIC & 66.8 & 72.7 & 69.8 \\ \midrule
    -HRG
    & 66.6 (-0.2)
    & 68.8 (-3.9)
    & 67.7 (-2.1) \\
    -LGCE
    & 61.9 (-4.9)
    & 70.9 (-1.8)
    & 66.4 (-3.4) \\
    MSE (no GW)
    & 65.9 (-0.9)
    & 65.4 (-7.3)
    & 65.7 (-4.1) \\ \bottomrule
  \end{tabular}
  \caption{Component ablations in bAcc\%. The no-GW variant replaces GW with correspondence-preserving MSE.}
  \label{tab:ablation_components}
\end{table}

We benchmark Placonic against published pathology CLIPs, including PLIP~\cite{huang_visuallanguage_2023}, Quilt-Net~\cite{ikezogwo_quilt-1m_2023}, CONCH~\cite{lu_visual-language_2024}, PathGen-CLIP-L~\cite{sun_pathgen-16m_2024}, KEP-B-16~\cite{zhou_knowledge-enhanced_2024}, KEEP~\cite{ZHOU2026777}, MUSK~\cite{xiang_visionlanguage_2025}, ConceptCLIP~\cite{nie2025conceptclip}, and CPath-CLIP~\cite{sun2025cpath}. Tables~\ref{tab:scaling} and~\ref{tab:scaling_wsi} position published checkpoints trained with different data at comparable model capacities, while the matched framework comparison in Table~\ref{tab:8m_exp} provides controlled evidence for the training method. ConceptCLIP and CPath-CLIP also use substantially larger 0.9B and 3B architectures.

The 12 FOV-level zero-shot classification tasks are:
CRC-100K~\cite{kather_predicting_2019},
SICAP~\cite{SILVARODRIGUEZ2020105637},
BACH~\cite{ARESTA2019122},
CRC-MSI~\cite{Kather2019Deep},
RenalCell~\cite{brummer_computational_2023},
SkinCancer~\cite{kriegsmann_2022_skin},
Databiox~\cite{BOLHASANI2020100341},
Osteo~\cite{mishra_2017_histopathological},
PatchCamelyon~\cite{veeling_2018_rotation},
TCGA-UT~\cite{KomuraUniversal2022},
ColonPath~\cite{wang2023real},
and BRACS~\cite{Brancati_2022_BRACS}.
SICAPv2, BACH, SkinCancer, Databiox, PatchCamelyon, ColonPath, and BRACS are OOD: they are independent of TCGA and absent from Placonic's training corpus. CRC-100K, CRC-MSI, RenalCell, Osteo, and TCGA-UT are TCGA-derived, so we report them only as in-domain transfer and exclude them from OOD averages.
Pre-training uses tissue images from these sources as unlabeled inputs. The corresponding columns therefore quantify label-free in-domain transfer from TCGA-derived imagery.
The five WSI-level zero-shot classification tasks are:
COAD, RCC, BRCA,
and LUNG,
images from TCGA and labeled by MSCPT~\cite{han2025mscpt}.
BRACS (WSI)~\cite{Brancati_2022_BRACS} is the WSI-level OOD task.
All WSI-level tasks are evaluated with Mi-Zero~\cite{Lu_2023_CVPR}. Together, the benchmark contains 17 evaluation settings from 16 datasets because BRACS is evaluated at both FOV and WSI levels.

Placonic-B and Placonic-L achieve the best overall average FOV and WSI performance, respectively, within their comparable-capacity groups, although the leading model varies by task. Their averages on the seven OOD FOV tasks are 64.8 and 65.4, and both models lead their respective groups on the OOD BRACS WSI task. With 150M and 400M parameters, they also remain competitive with the larger model group.

Supplementary linear-probe experiments (Appendix Tables~\ref{tab:lp-roi} and~\ref{tab:lp-wsi}) evaluate frozen Placonic features under supervised ROI- and WSI-level transfer, providing complementary evidence on representation quality beyond the zero-shot setting.

\begin{figure}[ht]
  \centering
  \includegraphics[width=\columnwidth]{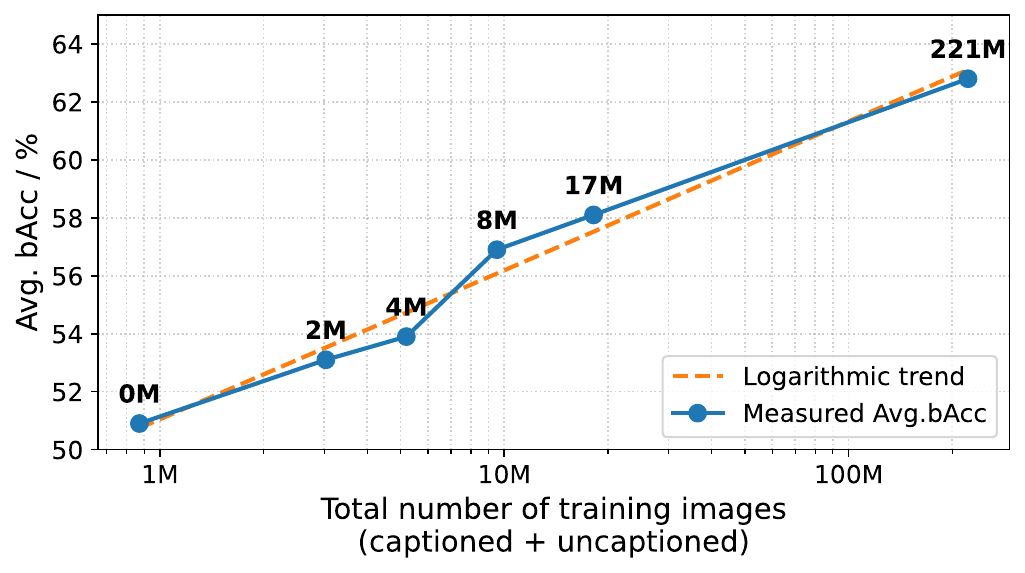}
  \caption{LACONIC over six measured training volumes on a logarithmic horizontal axis.}
  \label{fig:scaling_law}
\end{figure}

\paragraph{Observed scaling trend.}
We measure performance across data volume by training additional ViT-B/16 models on randomly sampled subsets of 17{,}289{,}600 (17M), 4{,}322{,}400 (4M), and 2{,}161{,}200 (2M) unlabeled images, using the same $871\text{K}$ captioned pairs and hyperparameters.
Figure~\ref{fig:scaling_law} combines these runs with the 8M framework-validation model and the 221M Placonic-B model. The six measured points increase approximately linearly with log data volume.
We report this as an empirical trend over the measured range.

\subsection{Placonic-VLM}\label{sec:vllm}
Following LLaVA~\cite{liu2023llava}, Placonic-VLM connects penultimate visual tokens to Qwen3-14B~\cite{qwen3technicalreport} through a 6-layer Qformer and applies LoRA to both backbones. After PathMMU hash deduplication~\cite{10.1007/978-3-031-73033-7_4,gilal2025pathvlmeval}, PCaption-0.5M~\cite{pa-llava-bibm}, PathCap, and Quilt-LLaVA~\cite{Seyfioglu_2024_CVPR} provide 741,016 alignment pairs and 406,040 instruction conversations; the full recipe appears in the appendix under \emph{\nameref{app:vlm_training}}.

We evaluate the available PubMed, EduContent, and Atlas subsets against the general and pathology VLMs in Table~\ref{tab:pathmmu}~\cite{geminiteam2024gemini15unlockingmultimodal,Qwen3-VL,NEURIPS2023_llavamed,sun_pathgen-16m_2024,sun2025cpath}. Placonic-VLM has the best reported average in this published-system comparison, whose baseline results are partially sourced from CPath-Omni. Because these systems differ in architecture and training data, Table~\ref{tab:pathmmu} serves as a system-level comparison; the matched framework and ablation experiments provide the controlled evidence for LACONIC. Human reference values are available only for the Tiny subsets, where Placonic-VLM matches or exceeds them on EduContent and Atlas.

\subsection{Ablation Studies}
\label{sec:ablation}
\paragraph{Component and filter ablations.}
Table~\ref{tab:ablation_components} shows that removing HRG or LGCE and replacing GW with correspondence-preserving MSE each reduce average performance. Supplementary controls (Appendix Tables~\ref{tab:alternative_graph_denoising}--\ref{tab:ablation_hyperparams} and Appendix Equation~\ref{eq:gw_logics_loss_w}) cover $\lambda$, $k_{\mathrm{HRG}}$, $\tau$, modality weighting, and magnitude-weighted, Tikhonov, heat, and personalized-PageRank filters~\cite{shuman2013emerging,gasteiger2019diffusion}. The selected $(k_{pc},k_{\mathrm{HRG}},\tau,\lambda)=(32,5,0.8,1)$ varies by only 0.3 average points for $\tau\in[0.7,0.9]$, with equal modality weighting performing best.

\section{Conclusion}
In this work, we propose LACONIC, a framework that pioneers the modeling of mini-batches as graph signals in the data space.
By integrating high-affinity pruning and low-frequency graph filtering, our method effectively decouples robust semantic consensus from retrieval noise, enabling successful data scaling of pre-training to 221 million unlabeled images.
Evaluations demonstrate that among similarly sized models, LACONIC achieved state-of-the-art overall results across 16 zero-shot datasets and empowers visual LLM to exceed the reported human reference on the PathMMU subsets, marking a significant step toward clinical-grade pathology AI systems.

\section*{Acknowledgments}
Lei Chen's work is partially supported by National Key Research and Development Program of China Grant No. 2023YFF0725100, National Science Foundation of China (NSFC) under Grant No. U22B2060, Guangdong-Hong Kong Technology Innovation Joint Funding Scheme Project No. 2024A0505040012, Guangdong Provincial Key Lab of Intelligent Polyethylene Material R\&D \& Automated Design (No. 2026B1212020014); Guangdong Basic and Applied Basic Research Foundation Project (No. 2025B1515130003); University Key Laboratories of Guangdong Province (No. AGP2026P0470), the Hong Kong RGC GRF Project 16213620, RIF Project R6020-19, AOE Project AoE/E-603/18, Theme-based project TRS T41-603/20R, CRF Project C2004-21G, Key Areas Special Project of Guangdong Provincial Universities 2024ZDZX1006, Guangdong Province Science and Technology Plan Project 2023A0505030011, Guangzhou municipality big data intelligence key lab, 2023A03J0012, Hong Kong ITC ITF grants MHX/078/21 and PRP/004/22FX, Hong Kong ITC TC-SKLCRCC26EG01, Zhujiang scholar program 2021JC02X170, Microsoft Research Asia Collaborative Research Grant, HKUST-Webank joint research lab, 2025 HKUST Shenzhen-Hong Kong Collaborative Innovation Institute Green Sustainability Special Fund from Shui On Xintiandi and the InnoSpace GBA, and HKUST(GZ) - CMCC(Guangzhou Branch) Metaverse Joint Innovation Lab under Grant No. P00659.

\begingroup
\small
\setlength{\bibsep}{0.70\baselineskip plus 1pt minus 0.5pt}
\bibliography{aaai2027}
\endgroup

% The supplement originally used its own counters. Flush all main-paper
% floats before restoring its local numbering and unnumbered headings.
\clearpage
\appendix
\setcounter{equation}{0}
\setcounter{table}{0}
\setcounter{figure}{0}
\renewcommand{\tablename}{Appendix Table}
\renewcommand{\figurename}{Appendix Figure}
\section*{Appendix}
\input{Appendix}

\end{document}

%% file: Appendix.tex
\subsection{Algorithmic Details of LACONIC}
\label{app:laconic_algorithm}

\begin{algorithm}[H]
  \captionsetup{font=small,labelsep=colon,justification=raggedright}
  \caption{Low-frequency Graph-Induced \mbox{Canonical Supervision}}
  \label{alg:logics}
  \begin{algorithmic}
    \STATE {\bfseries Input:} Directed HRG affinity $\mathbf{A}$ and threshold $\tau$.
    \STATE {\bfseries Output:} Canonical target $\mathbf{S}_{\mathrm{CRS}}$.
    \STATE Detach $\mathbf{A}$; all following target construction is executed without gradients.
    \STATE $\mathbf{W}\leftarrow(\mathbf{A}+\mathbf{A}^{\top})/2$.
    \STATE $\mathbf{D}\leftarrow\operatorname{Diag}(\mathbf{W}\mathbf{1})$;
      $\mathbf{M}\leftarrow\mathbf{D}^{-1/2}\mathbf{W}\mathbf{D}^{-1/2}$.
    \STATE Eigendecompose $\mathbf{M}=\mathbf{\Phi}\mathbf{\Lambda}\mathbf{\Phi}^{\top}$,
      where $\mathbf{\Phi}$ contains eigenvectors and
      $\mathbf{\Lambda}=\operatorname{Diag}(\lambda_1,\ldots,\lambda_N)$,
      with $\lambda_1\geq\cdots\geq\lambda_N$.
    \STATE $m\leftarrow\min\{k\mid
      \sum_{i=1}^{k}|\lambda_i|/\sum_{j=1}^{N}|\lambda_j|\geq\tau\}$.
    \STATE $\mathbf{U}_m\leftarrow\mathbf{\Phi}_{:,1:m}$;
      $\mathbf{Q}\leftarrow\mathbf{U}_m\mathbf{U}_m^{\top}$.
    \STATE $\mathbf{R}\leftarrow\operatorname{Diag}(\operatorname{diag}(\mathbf{Q}))$.
    \STATE $\mathbf{S}_{\mathrm{CRS}}
      \leftarrow\mathbf{R}^{-1/2}\mathbf{Q}\mathbf{R}^{-1/2}$.
    \STATE \textbf{return} $\mathbf{S}_{\mathrm{CRS}}$
  \end{algorithmic}
\end{algorithm}

\subsection{Training and Computational Details}
\label{app:training_efficiency}

\paragraph{Optimization.}
All framework-validation methods use OpenAI CLIP/B-16 initialization and the data allocation defined in the main paper; every method that consumes unlabeled images receives the identical unlabeled subset. LACONIC and pseudo-caption baselines assign one index space to all images in $\mathcal{D}_a\cup\mathcal{D}_u$ and sample images uniformly without anchor/unlabeled stratification, so a batch may contain only unlabeled samples. Following their original protocols, S-CLIP and SemiCLIP instead construct every batch with equal numbers of anchor and unlabeled samples. Models are trained for 15 epochs with a global batch size of 4,096 and a learning rate of $10^{-5}$ on eight 80GB GPUs. We use Adam with weight decay 0.1, a constant learning-rate schedule after a 0.03 warmup ratio, and bfloat16 precision throughout training.

No stochastic image augmentation is applied beyond deterministic input preprocessing. We retain OpenCLIP's default learnable logit-scale implementation without modification and report the final checkpoint after the last training epoch, without validation-based checkpoint selection. Shared optimization settings are fixed across methods; method-specific hyperparameters for S-CLIP and SemiCLIP are copied directly from their main experiments without an additional search.

\paragraph{Offline preprocessing cost.}
For the 8,644,800-image framework-validation pool, the retrieval pipeline used by PC-HL, PC-SL, and LACONIC requires 10.4 GPU-hours: 8.6 GPU-hours for frozen visual-feature extraction and 1.8 GPU-hours for top-$k$ caption retrieval with FAISS. S-CLIP and SemiCLIP each require 11.2 GPU-hours to generate their classifier-based pseudo-labels for the same image pool. These are one-time preprocessing costs and are excluded from online training throughput.

Full-scale configurations follow the prespecified recipe and final-checkpoint rule. Statistical variability is evaluated in the controlled annotation-efficiency experiment using five matched random splits; published-checkpoint comparisons are descriptive system-level results.

\paragraph{Accelerated GW optimization.}
For the squared loss in Equation~\ref{eq:entropic_gw} of the main text, the transport-cost matrix can be evaluated as
\begin{equation}
\label{eq:gw_factorization}
\begin{aligned}
\mathbf{G}(\mathbf{P})={}&
(\mathbf{C}^{\odot 2}\mathbf{a})\mathbf{1}^{\top}
+\mathbf{1}(\mathbf{C}'^{\odot 2}\mathbf{b})^{\top}\\
&-2\mathbf{C}\mathbf{P}\mathbf{C}'^{\top}.
\end{aligned}
\end{equation}
For the symmetric relation matrices used here, Equation~\ref{eq:gw_factorization} replaces the explicit fourth-order cost tensor in Equation~\ref{eq:entropic_gw} with dense $N\times N$ matrix products. Auxiliary storage drops from $O(N^4)$ to $O(N^2)$; each transport-cost update is $O(N^3)$ and each Sinkhorn scaling step is $O(N^2)$. The entropic solve uses $\varepsilon=0.05$, exactly five Sinkhorn iterations, and no additional numerical-stabilization procedure.

Our global mini-batch has $N=4{,}096$, so each affinity or transport matrix contains $N^2=16{,}777{,}216$ elements, corresponding to 32 MiB under bfloat16 training. The matrices exist only for the current batch, are discarded after the update, and do not grow with the 221M-image corpus. At a fixed image count and batch size, the measured training throughput is nearly identical to standard CLIP.

\subsection{Placonic-VLM Training Details}
\label{app:vlm_training}
Placonic-VLM uses a 6-layer Qformer to map penultimate-layer visual tokens into Qwen3-14B's embedding space. Stage 1 optimizes only the MLP projector on 741,016 image--dialogue pairs. Stage 2 fine-tunes the projector and LoRA parameters attached to the visual encoder and LLM on 406,040 complex conversations and question--answering pairs. Both stages use batch size 4 with 12 gradient-accumulation steps, learning rate $10^{-4}$, gradient clipping at 1.0, a 0.12 warmup ratio, and 9 epochs.

\subsection{Human Evaluation of Pseudo-Caption Relevance}
\label{app:pseudo_caption_evaluation}

For the adopted $k_{pc}=32$ setting, we randomly sample 200 unlabeled pathology patches and evaluate all 32 retrieved pseudo-captions for each patch, yielding 6,400 image--caption pairs. Two pathologists inspect every pair using three categories: \emph{fully relevant}, where the caption provides image-supported pathological content; \emph{partially relevant}, where relevant content is accompanied by unrelated information; and \emph{irrelevant/incorrect}, where the caption is unrelated, erroneous, or uninformative. Pairs receiving discordant judgments from the two pathologists are conservatively included in the partially relevant category.

\begin{figure*}[!t]
  \centering
  \includegraphics[width=0.78\textwidth]{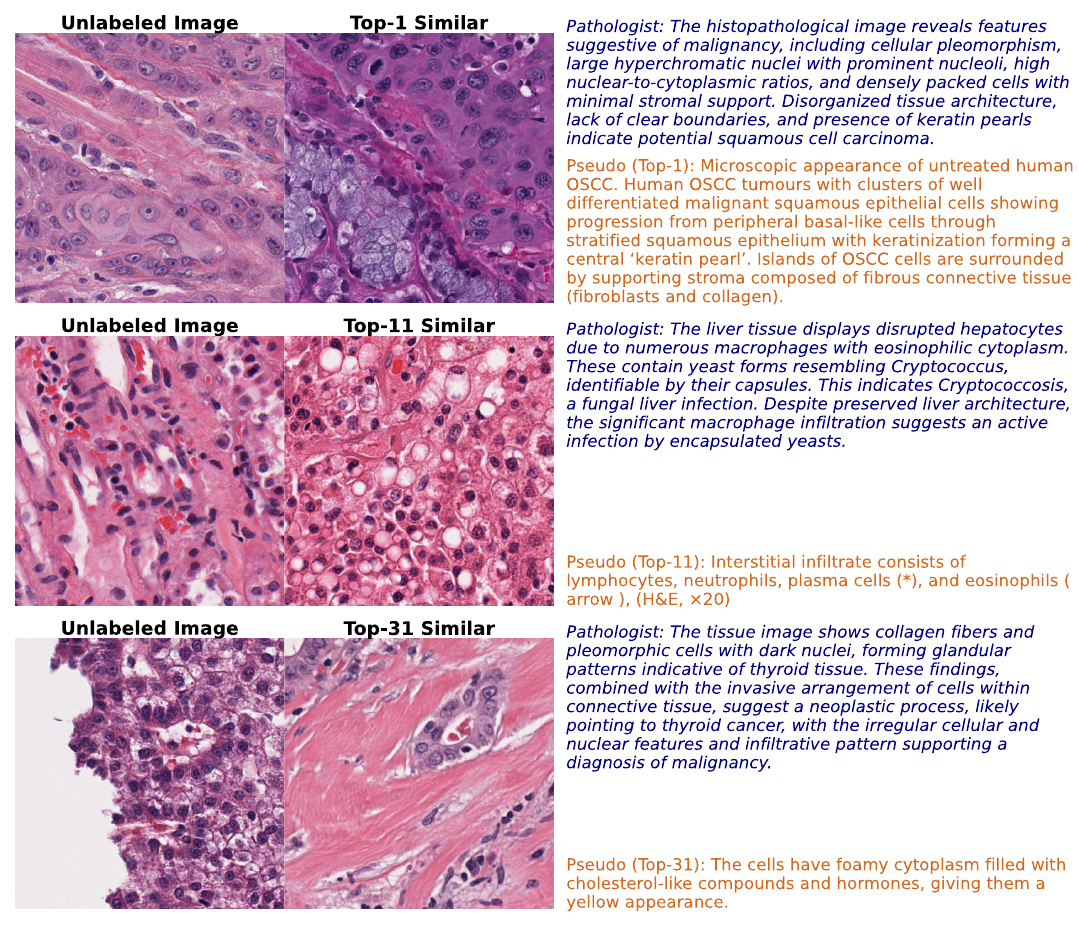}
  \caption{Pseudo-caption examples at retrieval ranks 1, 11, and 31 among the 32 retrieved neighbors. Pathologist comments indicate that relevance generally decreases with rank, while the lower-ranked caption remains partially related to the unlabeled query.}
  \label{fig:caption_quality}
\end{figure*}

\begin{table}[!htbp]
  \centering
  \small
  \begin{tabular}{lrr}
    \toprule
    Reported category & Count & Percentage \\
    \midrule
    Fully relevant & 3,977 & 62.14\% \\
    Partially relevant or discordant & 1,640 & 25.63\% \\
    Irrelevant, incorrect, or uninformative & 783 & 12.23\% \\
    \midrule
    Total & 6,400 & 100.00\% \\
    \bottomrule
  \end{tabular}
  \caption{Pseudo-caption relevance evaluation by two pathologists. Discordant judgments are grouped with partially relevant pairs.}
  \label{tab:pseudo_caption_human_eval}
\end{table}

The first two reported categories contain 87.77\% of the retrieved pseudo-captions, including 62.14\% judged fully relevant. Discordant judgments are conservatively assigned to the partially relevant category; Appendix Table~\ref{tab:pseudo_caption_human_eval} reports relevance counts under this aggregation rule. The audit evaluates patch--caption relevance.

\subsection{Annotation Efficiency Validation}
\label{app:annotation_efficiency}

\paragraph{Controlled data split.}
We evaluate annotation efficiency using the same 871,337 curated pathology image--text pairs as the full anchor set. At each retention ratio, five independently sampled subsets retain their captions as $\mathcal{D}_a$; the remaining captions are removed, and their images form $\mathcal{D}_u$. Every configuration uses the same image pool and differs only in caption supervision. Within a repetition, LACONIC and all baselines share the retained-anchor split.

\paragraph{Training and evaluation.}
All configurations follow the framework-validation training recipe in the main paper, including model initialization, optimization, and prompt ensembling. We evaluate zero-shot balanced accuracy on PatchCamelyon and compare the five-run aggregate at each retention ratio with both the full-anchor model and all baselines trained under the same annotation budget.

\paragraph{Results.}
Appendix Table~\ref{tab:annotation_efficiency_runs} reports all runs. LACONIC achieves the highest mean at each retention ratio. At 10\%, it reaches $58.15\!\pm\!4.67$ bAcc, 4.15 points above the strongest baseline, PC-SL. At 20\%, LACONIC reaches $63.30\!\pm\!3.43$, 1.74 points below the full-anchor reference and 4.21 points above PC-SL. Retaining 50\% of the captions raises LACONIC to $64.11\!\pm\!1.87$, 0.93 points below the full-anchor reference and 4.88 points above PC-SL.

\begin{table*}[t]
  \centering
  \small
  \setlength{\tabcolsep}{6pt}
  \begin{tabular*}{\textwidth}{@{\extracolsep{\fill}}rlrrrrrrr@{}}
    \toprule
    Captions & Method & Run 1 & Run 2 & Run 3 & Run 4 & Run 5 & Mean & SD \\
    \midrule
    10\% & ITP      & 39.40 & 49.07 & 61.63 & 50.94 & 33.06 & 46.82 & 11.02 \\
          & S-CLIP   & 37.89 & 55.35 & 59.46 & 57.07 & 54.93 & 52.94 &  8.60 \\
          & SemiCLIP & 42.41 & 56.58 & 55.43 & 60.60 & 48.63 & 52.73 &  7.20 \\
          & PC-HL    & 45.39 & 51.79 & 60.10 & 53.02 & 41.20 & 50.30 &  7.29 \\
          & PC-SL    & 65.46 & 48.72 & 52.95 & 49.34 & 53.53 & 54.00 &  6.75 \\
          & \textbf{LACONIC} & 62.66 & 54.88 & 57.25 & 52.72 & 63.24 & \textbf{58.15} & 4.67 \\
    \midrule
    20\% & ITP      & 33.11 & 50.81 & 54.98 & 52.56 & 50.39 & 48.37 &  8.72 \\
          & S-CLIP   & 56.73 & 58.63 & 59.94 & 44.18 & 53.42 & 54.58 &  6.31 \\
          & SemiCLIP & 58.02 & 54.24 & 64.93 & 50.13 & 57.98 & 57.06 &  5.47 \\
          & PC-HL    & 55.89 & 48.36 & 60.96 & 52.32 & 60.07 & 55.52 &  5.29 \\
          & PC-SL    & 57.89 & 56.46 & 53.27 & 61.96 & 65.87 & 59.09 &  4.91 \\
          & \textbf{LACONIC} & 66.61 & 60.90 & 62.64 & 59.31 & 67.04 & \textbf{63.30} & 3.43 \\
    \midrule
    50\% & ITP      & 56.44 & 55.11 & 60.70 & 57.55 & 59.50 & 57.86 &  2.26 \\
          & S-CLIP   & 61.62 & 54.32 & 57.43 & 51.84 & 56.79 & 56.40 &  3.66 \\
          & SemiCLIP & 60.58 & 59.67 & 56.91 & 61.50 & 55.24 & 58.78 &  2.62 \\
          & PC-HL    & 64.11 & 58.69 & 51.97 & 57.87 & 53.56 & 57.24 &  4.77 \\
          & PC-SL    & 55.19 & 63.83 & 62.57 & 58.45 & 56.11 & 59.23 &  3.84 \\
          & \textbf{LACONIC} & 62.60 & 65.27 & 66.81 & 63.33 & 62.54 & \textbf{64.11} & 1.87 \\
    \midrule
    100\% & Full anchor & 65.04 & -- & -- & -- & -- & 65.04 & -- \\
    \bottomrule
  \end{tabular*}
  \caption{PatchCamelyon zero-shot bAcc (\%) under caption retention. Each run uses an independently sampled caption subset shared by all methods at the same ratio. SD is the sample standard deviation over five runs; the full-anchor reference was trained once.}
  \label{tab:annotation_efficiency_runs}
\end{table*}

\subsection{Linear Probe Evaluations}
\label{app:linear_probes}

Supervised linear probes assess the frozen visual representations on ROI- and WSI-level labeled datasets. For each task, we randomly partition the complete dataset into 80\% training and 20\% held-out evaluation subsets, fit a linear classification head, and repeat the split 10 times. Tables report mean balanced accuracy and standard deviation. The main paper reports zero-shot results separately.

\paragraph{ROI-level task evaluation.} Each frozen visual encoder receives a single trainable linear classification layer. All models use batch size 64, learning rate $10^{-3}$, and five epochs. Appendix Table~\ref{tab:lp-roi} reports the results.
% Place the two linear-probe tables together.
\begin{table*}[!p]
  \centering
  \small
  \setlength{\tabcolsep}{1.388pt}
  \begin{tabular}{l ccccc ccccccc c}
    \toprule
    \multirow{2}{*}{Model} & \multicolumn{5}{c}{In-Domain} & \multicolumn{7}{c}{Out-of-Distribution} & \multirow{2}{*}{Avg.} \\
    \cmidrule(lr){2-6} \cmidrule(lr){7-13}
    & C100K & CMSI & RCell & Osteo & UT & SICAP & BACH & SkinCa & Datbx & PCam & CoPath & BRACS & \\
    \midrule
    \multicolumn{14}{l}{\textit{CLIP/ViT-B models}} \\
    PLIP       & 41.6{\footnotesize$\pm$1.2} & 63.6{\footnotesize$\pm$0.8} & 33.3{\footnotesize$\pm$0.3} & 34.6{\footnotesize$\pm$2.5} & 43.0{\footnotesize$\pm$0.1} & 25.3{\footnotesize$\pm$0.7} & 24.5{\footnotesize$\pm$1.7} & 52.8{\footnotesize$\pm$0.2} & 33.4{\footnotesize$\pm$0.1} & 84.1{\footnotesize$\pm$0.2} & 50.0{\footnotesize$\pm$0.0} & 14.4{\footnotesize$\pm$0.6} & 41.7 \\
    Quilt      & \underline{71.7}{\footnotesize$\pm$0.9} & 67.8{\footnotesize$\pm$0.2} & \underline{66.2}{\footnotesize$\pm$0.3} & 34.0{\footnotesize$\pm$1.9} & 57.4{\footnotesize$\pm$0.2} & \textbf{33.8}{\footnotesize$\pm$2.1} & 29.7{\footnotesize$\pm$3.0} & \underline{83.5}{\footnotesize$\pm$0.3} & 33.0{\footnotesize$\pm$0.5} & \underline{87.1}{\footnotesize$\pm$0.1} & \textbf{77.5}{\footnotesize$\pm$4.5} & 14.8{\footnotesize$\pm$3.6} & \underline{54.7} \\
    KEP        & 62.0{\footnotesize$\pm$1.3} & 66.3{\footnotesize$\pm$0.3} & 57.6{\footnotesize$\pm$0.2} & 36.3{\footnotesize$\pm$2.5} & 50.4{\footnotesize$\pm$0.1} & 26.2{\footnotesize$\pm$0.8} & 33.0{\footnotesize$\pm$1.9} & 69.0{\footnotesize$\pm$0.2} & \underline{34.3}{\footnotesize$\pm$0.8} & 85.2{\footnotesize$\pm$0.2} & 67.0{\footnotesize$\pm$2.2} & \textbf{18.5}{\footnotesize$\pm$1.7} & 50.5 \\
    CONCH      & 47.4{\footnotesize$\pm$3.0} & \underline{70.8}{\footnotesize$\pm$0.4} & 55.8{\footnotesize$\pm$0.7} & \underline{36.9}{\footnotesize$\pm$2.7} & \underline{62.8}{\footnotesize$\pm$0.1} & 26.7{\footnotesize$\pm$2.7} & \textbf{33.4}{\footnotesize$\pm$5.5} & 71.7{\footnotesize$\pm$0.2} & 32.6{\footnotesize$\pm$1.6} & 86.9{\footnotesize$\pm$0.2} & 63.3{\footnotesize$\pm$2.1} & \underline{17.9}{\footnotesize$\pm$3.3} & 50.5 \\
    \rowcolor{lightskyblue} Placonic-B & \textbf{78.7}{\footnotesize$\pm$1.2} & \textbf{79.2}{\footnotesize$\pm$0.3} & \textbf{73.1}{\footnotesize$\pm$0.3} & \textbf{40.3}{\footnotesize$\pm$1.8} & \textbf{82.8}{\footnotesize$\pm$0.2} & \underline{32.0}{\footnotesize$\pm$4.2} & \underline{32.6}{\footnotesize$\pm$7.6} & \textbf{95.1}{\footnotesize$\pm$0.4} & \textbf{34.4}{\footnotesize$\pm$1.2} & \textbf{95.4}{\footnotesize$\pm$0.1} & \underline{74.1}{\footnotesize$\pm$2.9} & 15.8{\footnotesize$\pm$4.2} & \textbf{61.1} \\
    \midrule
    \multicolumn{14}{l}{\textit{CLIP/ViT-L models}} \\
    PathGen-L  & \underline{93.2}{\footnotesize$\pm$0.5} & \textbf{75.7}{\footnotesize$\pm$0.7} & \textbf{80.8}{\footnotesize$\pm$0.4} & 37.7{\footnotesize$\pm$3.6} & \textbf{74.5}{\footnotesize$\pm$0.2} & \underline{43.6}{\footnotesize$\pm$4.1} & 37.6{\footnotesize$\pm$4.7} & \textbf{93.0}{\footnotesize$\pm$0.5} & 33.7{\footnotesize$\pm$0.9} & \textbf{91.8}{\footnotesize$\pm$0.1} & \textbf{94.9}{\footnotesize$\pm$1.5} & \underline{21.2}{\footnotesize$\pm$2.5} & \underline{64.8} \\
    MUSK       & 33.0{\footnotesize$\pm$1.3} & 67.9{\footnotesize$\pm$0.2} & 51.7{\footnotesize$\pm$0.5} & 33.3{\footnotesize$\pm$0.0} & 57.2{\footnotesize$\pm$0.1} & 25.0{\footnotesize$\pm$0.0} & 31.6{\footnotesize$\pm$3.9} & 64.7{\footnotesize$\pm$0.2} & 33.3{\footnotesize$\pm$0.0} & 89.3{\footnotesize$\pm$0.2} & 50.0{\footnotesize$\pm$0.0} & 17.2{\footnotesize$\pm$1.8} & 46.2 \\
    KEEP       & 64.9{\footnotesize$\pm$3.3} & 72.4{\footnotesize$\pm$0.3} & 62.7{\footnotesize$\pm$0.3} & \underline{38.9}{\footnotesize$\pm$4.0} & \underline{71.3}{\footnotesize$\pm$0.1} & 35.9{\footnotesize$\pm$2.9} & \underline{39.0}{\footnotesize$\pm$6.5} & 82.9{\footnotesize$\pm$0.2} & \underline{34.5}{\footnotesize$\pm$1.1} & 90.5{\footnotesize$\pm$0.2} & 59.4{\footnotesize$\pm$3.3} & 19.8{\footnotesize$\pm$4.8} & 56.0 \\
    \rowcolor{lightskyblue} Placonic-L & \textbf{93.5}{\footnotesize$\pm$0.5} & \underline{75.3}{\footnotesize$\pm$0.4} & \underline{79.8}{\footnotesize$\pm$0.3} & \textbf{51.1}{\footnotesize$\pm$7.8} & 70.5{\footnotesize$\pm$0.4} & \textbf{47.5}{\footnotesize$\pm$1.3} & \textbf{54.8}{\footnotesize$\pm$4.8} & \underline{91.7}{\footnotesize$\pm$0.6} & \textbf{38.6}{\footnotesize$\pm$1.9} & \underline{90.6}{\footnotesize$\pm$0.3} & \underline{94.6}{\footnotesize$\pm$0.5} & \textbf{31.8}{\footnotesize$\pm$7.3} & \textbf{68.3} \\
    \midrule
    \multicolumn{14}{l}{\textit{\color{graytext}Substantially larger models}} \\
    \textcolor{graytext}{Concept} & \textcolor{graytext}{42.7{\footnotesize$\pm$0.8}} & \textcolor{graytext}{67.0{\footnotesize$\pm$0.6}} & \textcolor{graytext}{45.6{\footnotesize$\pm$0.8}} & \textcolor{graytext}{33.3{\footnotesize$\pm$0.0}} & \textcolor{graytext}{48.9{\footnotesize$\pm$0.1}} & \textcolor{graytext}{34.5{\footnotesize$\pm$7.2}} & \textcolor{graytext}{33.9{\footnotesize$\pm$4.8}} & \textcolor{graytext}{60.7{\footnotesize$\pm$0.2}} & \textcolor{graytext}{33.3{\footnotesize$\pm$0.0}} & \textcolor{graytext}{86.6{\footnotesize$\pm$0.3}} & \textcolor{graytext}{50.0{\footnotesize$\pm$0.0}} & \textcolor{graytext}{15.0{\footnotesize$\pm$1.7}} & \textcolor{graytext}{46.0} \\
    \textcolor{graytext}{CPath}   & \textcolor{graytext}{99.6{\footnotesize$\pm$0.1}} & \textcolor{graytext}{85.4{\footnotesize$\pm$0.4}} & \textcolor{graytext}{88.7{\footnotesize$\pm$1.5}} & \textcolor{graytext}{91.4{\footnotesize$\pm$1.8}} & \textcolor{graytext}{90.4{\footnotesize$\pm$0.4}} & \textcolor{graytext}{75.4{\footnotesize$\pm$2.4}} & \textcolor{graytext}{78.2{\footnotesize$\pm$8.7}} & \textcolor{graytext}{98.5{\footnotesize$\pm$0.1}} & \textcolor{graytext}{50.6{\footnotesize$\pm$4.0}} & \textcolor{graytext}{96.5{\footnotesize$\pm$0.1}} & \textcolor{graytext}{98.4{\footnotesize$\pm$0.2}} & \textcolor{graytext}{41.2{\footnotesize$\pm$2.2}} & \textcolor{graytext}{82.9} \\
    \bottomrule
  \end{tabular}
  \caption{ROI-level linear-probe bAcc (\%, mean $\pm$ standard deviation over 10 splits) for published pathology CLIP models grouped by size. Group best and runner-up means are \textbf{bold} and \underline{underlined}.}
  \label{tab:lp-roi}
\end{table*}

\paragraph{WSI-level task evaluation.} Tile embeddings from each frozen encoder feed two MIL heads, ABMIL~\cite{ilse2018attention} and ACMIL~\cite{zhang2024attention}. Both evaluations use batch size 1, learning rate $10^{-3}$, and five epochs. BRACS has too few WSIs for a seven-class split comparable to its ROI-level task, so we merge its labels into Benign, Atypical, and Malignant. Appendix Table~\ref{tab:lp-wsi} reports the results.
\begin{table*}[!p]
  \centering
  \small
  \setlength{\tabcolsep}{7.47pt}
  \begin{tabular}{ll cccc ccc c}
    \toprule
    \multirow{2}{*}{Method} & \multirow{2}{*}{Model} & \multicolumn{4}{c}{In-Domain} & \multicolumn{3}{c}{Out-of-Distribution} & \multirow{2}{*}{Avg.} \\
    \cmidrule(lr){3-6} \cmidrule(lr){7-9}
    & & COAD & RCC & BRCA & LUNG & BRACS & Camelyon16 & Camelyon17 & \\
    \midrule
    \multirow{14}{*}{ABMIL} & \multicolumn{9}{l}{\textit{CLIP/ViT-B models}} \\
    & PLIP       & 50.1{\footnotesize$\pm$0.7} & 82.8{\footnotesize$\pm$2.9} & \underline{65.8}{\footnotesize$\pm$4.4} & 87.5{\footnotesize$\pm$1.7} & 33.3{\footnotesize$\pm$0.0} & 52.8{\footnotesize$\pm$2.0} & 52.2{\footnotesize$\pm$3.6} & 60.6 \\
    & Quilt      & 50.3{\footnotesize$\pm$0.6} & 89.3{\footnotesize$\pm$1.0} & 63.5{\footnotesize$\pm$3.4} & 85.7{\footnotesize$\pm$1.1} & 44.0{\footnotesize$\pm$3.7} & 59.0{\footnotesize$\pm$8.3} & 48.9{\footnotesize$\pm$1.4} & 62.9 \\
    & KEP        & 50.1{\footnotesize$\pm$0.1} & 88.7{\footnotesize$\pm$3.1} & 62.8{\footnotesize$\pm$2.2} & 87.4{\footnotesize$\pm$0.8} & \underline{68.1}{\footnotesize$\pm$4.9} & 80.0{\footnotesize$\pm$5.7} & 50.2{\footnotesize$\pm$1.6} & 69.6 \\
    & CONCH      & \underline{51.2}{\footnotesize$\pm$0.3} & \underline{92.9}{\footnotesize$\pm$0.6} & 65.6{\footnotesize$\pm$2.1} & \underline{90.2}{\footnotesize$\pm$0.4} & 51.1{\footnotesize$\pm$2.3} & \underline{92.4}{\footnotesize$\pm$2.2} & \underline{56.9}{\footnotesize$\pm$1.6} & \underline{71.5} \\
    & \cellcolor{lightskyblue}Placonic-B & \cellcolor{lightskyblue}\textbf{72.2}{\footnotesize$\pm$0.4} & \cellcolor{lightskyblue}\textbf{93.8}{\footnotesize$\pm$0.6} & \cellcolor{lightskyblue}\textbf{81.6}{\footnotesize$\pm$1.2} & \cellcolor{lightskyblue}\textbf{93.7}{\footnotesize$\pm$0.4} & \cellcolor{lightskyblue}\textbf{89.4}{\footnotesize$\pm$2.4} & \cellcolor{lightskyblue}\textbf{100.0}{\footnotesize$\pm$0.0} & \cellcolor{lightskyblue}\textbf{88.6}{\footnotesize$\pm$0.8} & \cellcolor{lightskyblue}\textbf{88.5} \\
    \cmidrule{2-10}
    & \multicolumn{9}{l}{\textit{CLIP/ViT-L models}} \\
    & PathGen-L  & 50.0{\footnotesize$\pm$0.0} & \underline{92.4}{\footnotesize$\pm$1.8} & 65.1{\footnotesize$\pm$3.3} & 89.9{\footnotesize$\pm$1.5} & \textbf{82.8}{\footnotesize$\pm$3.1} & 70.0{\footnotesize$\pm$16.3} & 56.3{\footnotesize$\pm$3.9} & 72.3 \\
    & MUSK       & \underline{52.0}{\footnotesize$\pm$0.7} & 89.9{\footnotesize$\pm$1.3} & 66.6{\footnotesize$\pm$4.3} & 86.2{\footnotesize$\pm$3.2} & 38.5{\footnotesize$\pm$6.5} & 50.0{\footnotesize$\pm$0.0} & 51.2{\footnotesize$\pm$1.3} & 61.8 \\
    & KEEP       & 49.8{\footnotesize$\pm$0.3} & \underline{92.4}{\footnotesize$\pm$2.3} & \underline{72.5}{\footnotesize$\pm$3.8} & \underline{92.5}{\footnotesize$\pm$0.6} & 56.1{\footnotesize$\pm$5.8} & \textbf{90.3}{\footnotesize$\pm$6.1} & \underline{59.9}{\footnotesize$\pm$4.1} & \underline{73.4} \\
    & \cellcolor{lightskyblue}Placonic-L & \cellcolor{lightskyblue}\textbf{72.7}{\footnotesize$\pm$1.0} & \cellcolor{lightskyblue}\textbf{93.3}{\footnotesize$\pm$0.6} & \cellcolor{lightskyblue}\textbf{78.7}{\footnotesize$\pm$0.9} & \cellcolor{lightskyblue}\textbf{93.2}{\footnotesize$\pm$0.7} & \cellcolor{lightskyblue}\underline{74.1}{\footnotesize$\pm$4.7} & \cellcolor{lightskyblue}\underline{86.2}{\footnotesize$\pm$7.5} & \cellcolor{lightskyblue}\textbf{80.2}{\footnotesize$\pm$0.4} & \cellcolor{lightskyblue}\textbf{82.6} \\
    \cmidrule{2-10}
    & \multicolumn{9}{l}{\textit{\color{graytext}Substantially larger models}} \\
    & \textcolor{graytext}{Concept} & \textcolor{graytext}{50.0{\footnotesize$\pm$0.0}} & \textcolor{graytext}{84.0{\footnotesize$\pm$7.7}} & \textcolor{graytext}{65.0{\footnotesize$\pm$2.3}} & \textcolor{graytext}{88.3{\footnotesize$\pm$1.1}} & \textcolor{graytext}{38.2{\footnotesize$\pm$4.6}} & \textcolor{graytext}{49.0{\footnotesize$\pm$2.0}} & \textcolor{graytext}{46.6{\footnotesize$\pm$1.0}} & \textcolor{graytext}{60.2} \\
    & \textcolor{graytext}{CPath}   & \textcolor{graytext}{51.1{\footnotesize$\pm$0.1}} & \textcolor{graytext}{93.9{\footnotesize$\pm$1.3}} & \textcolor{graytext}{75.8{\footnotesize$\pm$1.2}} & \textcolor{graytext}{74.3{\footnotesize$\pm$19.9}} & \textcolor{graytext}{45.3{\footnotesize$\pm$10.3}} & \textcolor{graytext}{50.0{\footnotesize$\pm$0.0}} & \textcolor{graytext}{71.6{\footnotesize$\pm$3.2}} & \textcolor{graytext}{66.0} \\
    \midrule
    \multirow{14}{*}{ACMIL}  & \multicolumn{9}{l}{\textit{CLIP/ViT-B models}} \\
    & PLIP       & 50.3{\footnotesize$\pm$0.1} & 88.3{\footnotesize$\pm$1.3} & 63.7{\footnotesize$\pm$1.7} & 87.3{\footnotesize$\pm$1.0} & 26.7{\footnotesize$\pm$1.2} & 69.0{\footnotesize$\pm$5.0} & 48.0{\footnotesize$\pm$1.4} & 61.9 \\
    & Quilt      & \underline{50.6}{\footnotesize$\pm$0.2} & 89.2{\footnotesize$\pm$1.3} & 63.2{\footnotesize$\pm$3.1} & 85.2{\footnotesize$\pm$1.2} & \underline{57.3}{\footnotesize$\pm$3.7} & 59.3{\footnotesize$\pm$6.0} & 48.0{\footnotesize$\pm$1.4} & 64.7 \\
    & KEP        & 49.2{\footnotesize$\pm$0.5} & 89.0{\footnotesize$\pm$0.9} & 70.6{\footnotesize$\pm$2.3} & 82.2{\footnotesize$\pm$0.5} & 48.6{\footnotesize$\pm$7.0} & 78.7{\footnotesize$\pm$6.0} & 54.2{\footnotesize$\pm$2.8} & 67.5 \\
    & CONCH      & 50.2{\footnotesize$\pm$0.1} & \underline{94.7}{\footnotesize$\pm$0.8} & \underline{73.2}{\footnotesize$\pm$1.5} & \underline{90.8}{\footnotesize$\pm$2.0} & 53.1{\footnotesize$\pm$3.8} & \underline{92.5}{\footnotesize$\pm$3.9} & \underline{60.0}{\footnotesize$\pm$3.3} & \underline{73.5} \\
    & \cellcolor{lightskyblue}Placonic-B & \cellcolor{lightskyblue}\textbf{75.8}{\footnotesize$\pm$0.7} & \cellcolor{lightskyblue}\textbf{95.5}{\footnotesize$\pm$0.8} & \cellcolor{lightskyblue}\textbf{82.5}{\footnotesize$\pm$0.5} & \cellcolor{lightskyblue}\textbf{93.6}{\footnotesize$\pm$0.4} & \cellcolor{lightskyblue}\textbf{80.0}{\footnotesize$\pm$4.7} & \cellcolor{lightskyblue}\textbf{100.0}{\footnotesize$\pm$0.0} & \cellcolor{lightskyblue}\textbf{94.0}{\footnotesize$\pm$1.7} & \cellcolor{lightskyblue}\textbf{88.8} \\
    \cmidrule{2-10}
    & \multicolumn{9}{l}{\textit{CLIP/ViT-L models}} \\
    & PathGen-L  & 50.0{\footnotesize$\pm$0.0} & 91.1{\footnotesize$\pm$4.0} & 74.0{\footnotesize$\pm$2.1} & 90.1{\footnotesize$\pm$1.9} & \textbf{65.8}{\footnotesize$\pm$2.4} & 78.5{\footnotesize$\pm$7.4} & 59.5{\footnotesize$\pm$1.1} & 72.7 \\
    & MUSK       & \underline{50.6}{\footnotesize$\pm$0.3} & \underline{92.3}{\footnotesize$\pm$0.8} & 64.7{\footnotesize$\pm$7.5} & 87.2{\footnotesize$\pm$0.6} & 33.3{\footnotesize$\pm$0.0} & 51.2{\footnotesize$\pm$0.5} & 54.7{\footnotesize$\pm$1.0} & 62.1 \\
    & KEEP       & 49.5{\footnotesize$\pm$0.6} & 92.2{\footnotesize$\pm$0.9} & \underline{74.2}{\footnotesize$\pm$1.0} & \underline{91.9}{\footnotesize$\pm$1.0} & 51.8{\footnotesize$\pm$5.3} & \underline{91.2}{\footnotesize$\pm$1.6} & \underline{61.5}{\footnotesize$\pm$2.6} & \underline{73.2} \\
    & \cellcolor{lightskyblue}Placonic-L & \cellcolor{lightskyblue}\textbf{71.0}{\footnotesize$\pm$0.6} & \cellcolor{lightskyblue}\textbf{92.9}{\footnotesize$\pm$0.3} & \cellcolor{lightskyblue}\textbf{80.4}{\footnotesize$\pm$0.6} & \cellcolor{lightskyblue}\textbf{96.7}{\footnotesize$\pm$0.2} & \cellcolor{lightskyblue}\underline{58.8}{\footnotesize$\pm$3.7} & \cellcolor{lightskyblue}\textbf{95.4}{\footnotesize$\pm$2.9} & \cellcolor{lightskyblue}\textbf{89.8}{\footnotesize$\pm$1.0} & \cellcolor{lightskyblue}\textbf{83.6} \\
    \cmidrule{2-10}
    & \multicolumn{9}{l}{\textit{\color{graytext}Substantially larger models}} \\
    & \textcolor{graytext}{Concept} & \textcolor{graytext}{49.8{\footnotesize$\pm$0.3}} & \textcolor{graytext}{80.0{\footnotesize$\pm$7.0}} & \textcolor{graytext}{66.4{\footnotesize$\pm$1.9}} & \textcolor{graytext}{90.3{\footnotesize$\pm$1.2}} & \textcolor{graytext}{48.3{\footnotesize$\pm$8.1}} & \textcolor{graytext}{50.0{\footnotesize$\pm$0.0}} & \textcolor{graytext}{50.9{\footnotesize$\pm$1.5}} & \textcolor{graytext}{62.2} \\
    & \textcolor{graytext}{CPath}   & \textcolor{graytext}{50.8{\footnotesize$\pm$1.7}} & \textcolor{graytext}{94.8{\footnotesize$\pm$1.8}} & \textcolor{graytext}{72.1{\footnotesize$\pm$2.1}} & \textcolor{graytext}{75.8{\footnotesize$\pm$21.0}} & \textcolor{graytext}{54.9{\footnotesize$\pm$15.8}} & \textcolor{graytext}{50.4{\footnotesize$\pm$0.8}} & \textcolor{graytext}{73.3{\footnotesize$\pm$2.7}} & \textcolor{graytext}{67.4} \\
    \bottomrule
  \end{tabular}
  \caption{WSI-level linear-probe bAcc (\%, mean $\pm$ standard deviation over 10 splits) for published pathology CLIP models grouped by size. Group best and runner-up means are \textbf{bold} and \underline{underlined}.}
  \label{tab:lp-wsi}
\end{table*}

Placonic-B and Placonic-L obtain the highest average linear-probe bAcc within their respective capacity groups under the reported splits. The probes measure supervised transfer, whereas the controlled LACONIC comparisons in the main paper measure zero-shot performance.

\subsection{Further Discussion of LACONIC}
\label{app:discussion}

\paragraph{Modality-wise CRS ablation.}

Every image in a mixed training batch is paired with either an original anchor caption or retrieved text. The current encoders produce separate $\hat{\mathbf{S}}_{\mathrm{image}}$ and $\hat{\mathbf{S}}_{\mathrm{text}}$. A single visually derived $\mathbf{S}_{\mathrm{CRS}}$ supervises both modalities. CRS depends only on cached visual affinities; retrieved text affects the online text similarity but not the target.

We introduce a text-branch weight $w\in[0,1]$ to Equation~\ref{eq:gw_logics_loss}; $w=0$ retains only image-side CRS supervision, $w=1$ retains only text-side CRS supervision, and $w=0.5$ weights both branches equally:

\begin{align}
  \label{eq:gw_logics_loss_w}
\mathcal{L}_{\mathrm{LACONIC}}
= {} & 2(1-w)\mathrm{GW}_{\varepsilon}
(\hat{\mathbf{S}}_{\mathrm{image}},\mathbf{S}_{\mathrm{CRS}}) \nonumber \\
& + 2w\mathrm{GW}_{\varepsilon}
(\hat{\mathbf{S}}_{\mathrm{text}},\mathbf{S}_{\mathrm{CRS}}),
\end{align}

We vary $w$ and train models with 8M unlabeled images following the Framework Validation recipe. Appendix Table~\ref{tab:ablation_ww} shows that text-only supervision reduces average bAcc from 69.8 to 56.9, while image-only supervision reaches 67.0. Equal weighting achieves the best result, establishing that both branches contribute and that image-side supervision provides the stronger individual signal.

\paragraph{Scope of the GW comparison.}
GW aligns relational geometry across a batch through a free transport plan. The plan represents geometry alignment rather than recovered correspondence between sample indices; the paired CLIP objective preserves sample identity. The correspondence-preserving MSE ablation is the direct same-index control. Fused or diagonal-constrained GW would add a second identity term instead of changing only the relational metric, so diagonal transport mass is outside the GW objective used here.

\paragraph{Coverage of existing ablations.}
The component and parameter ablations cover the removal and strength of both graph-processing stages. Setting $\lambda=0$ removes relational graph supervision. The $-\mathrm{HRG}$ variant uses the full affinity matrix, while $k_{\mathrm{HRG}}\in\{1,3,5,7,9\}$ varies pruning strength. Setting $\tau=1$ retains the complete spectrum and is identical to $-\mathrm{LGCE}$; $\tau\in\{0.6,0.7,0.8,0.9,1.0\}$ varies spectral-denoising strength. The alternative-filter experiments keep these controls fixed and test only LGCE replacements.

\paragraph{Comparable graph-denoising filters.}
We isolate filter choice by constructing the same HRG and replacing only LGCE. Let $\mathbf{L}=\mathbf{I}-\mathbf{M}$, and let $\mathbf{U}_m$ and $\mathbf{\Lambda}_m$ denote the basis and eigenvalues selected at $\tau=0.8$. We compare the magnitude-weighted low-rank kernel $\mathbf{K}_{\mathrm{LR}}=\mathbf{U}_m|\mathbf{\Lambda}_m|\mathbf{U}_m^\top$, Tikhonov smoothing $\mathbf{K}_{\mathrm{Tik}}=(\mathbf{I}+\mu\mathbf{L})^{-1}$~\cite{shuman2013emerging}, heat diffusion $\mathbf{K}_{\mathrm{Heat}}=\exp(-t\mathbf{L})$, and personalized-PageRank diffusion $\mathbf{K}_{\mathrm{PPR}}=(1-\alpha)(\mathbf{I}-\alpha\mathbf{M})^{-1}$~\cite{gasteiger2019diffusion}. Each kernel is converted to a relation target by $\mathbf{S}_{K}=\mathbf{R}_{K}^{-1/2}\mathbf{K}\mathbf{R}_{K}^{-1/2}$, where $\mathbf{R}_{K}=\operatorname{Diag}(\operatorname{diag}(\mathbf{K}))$, and is passed to the unchanged GW objective. We fix $\mu=1$ for Tikhonov smoothing, $t=1$ for heat diffusion, and $\alpha=0.2$ for PPR before evaluation.

\begin{table}[!htbp]
  \centering
  \small
  \setlength{\tabcolsep}{3.4pt}
  \begin{tabular}{lccc}
    \toprule
    Method & SkinCancer & PatchCam & Avg. \\
    \midrule
    \multicolumn{4}{l}{\textit{Existing coverage}} \\
    No graph regularization ($\lambda=0$) & 63.8 & 68.5 & 66.2 \\
    Full affinity ($-\mathrm{HRG}$) & 66.6 & 68.8 & 67.7 \\
    No spectral truncation ($\tau=1$) & 61.9 & 70.9 & 66.4 \\
    \midrule
    \multicolumn{4}{l}{\textit{LGCE replacements}} \\
    Magnitude-weighted low rank & \textbf{67.8} & 67.6 & 67.7 \\
    Tikhonov smoothing ($\mu=1$) & 63.0 & 68.5 & 65.7 \\
    Heat diffusion ($t=1$) & 61.5 & 71.5 & 66.5 \\
    PPR diffusion ($\alpha=0.2$) & 61.5 & 72.0 & 66.8 \\
    \midrule
    LACONIC & 66.8 & \textbf{72.7} & \textbf{69.8} \\
    \bottomrule
  \end{tabular}
  \caption{Graph-denoising controls and alternative filters under the 8.6M-unlabeled-image setting, in bAcc\%. Existing rows reproduce the corresponding component or parameter ablation. Best results are \textbf{bold}.}
  \label{tab:alternative_graph_denoising}
\end{table}

Appendix Table~\ref{tab:alternative_graph_denoising} shows that LGCE achieves the highest average bAcc and the best PatchCam result. Magnitude weighting improves SkinCancer by 1.0 point but reduces PatchCam by 5.1 points relative to LGCE, favoring one task at the expense of cross-task balance. The fixed soft filters also trail LGCE on average; heat and PPR remain close on binary PatchCam but each loses 5.3 points on multi-class SkinCancer. This pattern supports the batch-adaptive, equally weighted projector used by LGCE for balancing local discrimination and coarse structure.

\paragraph{Graph constructions and iterative smoothers.}
Mutual $k$NN is unsuitable as an HRG replacement because reciprocity can discard a source node's accepted top-$k$ evidence when the reverse rank falls outside the other node's neighborhood. Under nonuniform local density, this can leave nodes without retained edges. HRG instead preserves every node's strongest $k$ observations before symmetrization, guaranteeing outgoing support and retaining the union of directed high-confidence relations. Graph total-variation denoising~\cite{raguet2018cut} and mixed $\ell_1$--$\ell_2$ Elastic smoothing~\cite{liu2021elastic} require $N$ graph-signal solves, or one nonsmooth $N\times N$ matrix solve, for every sampled global batch. The resulting inner optimization is incompatible with training on 221M images and differs from the closed-form or eigendecomposition-based target builders evaluated above.

\paragraph{Learned graph methods.}
Pro-GNN jointly learns a persistent adjacency and a downstream GNN using task supervision and structural priors~\cite{jin2020graph}, while GADC derives a trainable graph convolution architecture from an adversarial min--max objective~\cite{liu2024gadc}. LACONIC instead constructs a transient graph whose vertices change with every mini-batch. A graph model fitted to one batch expires after a single CLIP update, so applying either method would require repeatedly training a new graph model inside the CLIP loop. This adds trainable parameters and an inner optimization objective rather than replacing CRS construction under the fixed framework. ID-MixGCL~\cite{zhang2023id} likewise presumes graph-structured samples: it forms augmented views of an input graph, preserves node identities across those views, and trains a GNN with mixed node representations and identity labels. The image--text samples used by CLIP have neither an input topology nor persistent node identities; LACONIC's graph exists only within the current batch to construct a detached supervision target. Adapting ID-MixGCL would thus require treating every sampled batch as a new graph-learning problem and adding graph augmentation, a GNN, and an additional contrastive objective. Such a system does not control for the effect of target denoising and is not a matched alternative to LGCE.

\paragraph{Controlled-comparison policy.}
A framework-level control must use the same anchor/unlabeled split and CLIP initialization, exclude extra generated corpora and target-task labels, and fit the same training budget. PRISM, TITAN, and PathAlign learn WSI--report alignment and cannot produce zero-shot scores across the full FOV/ROI suite. MR-PLIP and CPLIP require externally generated descriptions or dictionaries and provide no released checkpoint, so reproducing either method would change the data source and supervision structure. CLIPath consumes labeled target images, and Virchow has no text branch. PathCLIP benchmarking, MR-PHE, and PathVLM-Eval target robustness evaluation, inference-time aggregation, and VLM benchmarking, respectively. Tables~\ref{tab:scaling} and~\ref{tab:scaling_wsi} in the main text group published systems by capacity; they are descriptive published-checkpoint comparisons, not matched-data causal tests.

\paragraph{Evaluation scope.}
TCGA-derived columns are reported as in-domain transfer because unlabeled pre-training tissue may come from the same source; OOD averages contain only non-TCGA datasets. No downstream labels enter pre-training.

\begin{table}[!htbp]
  \centering
  \setlength{\tabcolsep}{7.16pt}
  \renewcommand{\arraystretch}{1.24}
  \begin{tabular}{lcccc}
    \toprule
    H.p. & Value & SkinCancer & PatchCamelyon & Avg. \\ \midrule
    $w$ & 0 & 64.6 & 69.3 & 67.0 \\
    & 0.25 & 66.6 & 71.0 & 68.8 \\
    & \textbf{0.5} & \textbf{66.8} & \textbf{72.7} & \textbf{69.8} \\
    & 0.75 & 62.2 & 70.8 & 66.5 \\
    & 1 & 54.7 & 59.0 & 56.9 \\ \bottomrule
  \end{tabular}
  \caption{Modality-wise CRS ablation controlled by the text-branch weight $w$, in bAcc\%.}
  \label{tab:ablation_ww}
\end{table}

% Keep the final two analyses and their tables in facing columns.
\clearpage
\subsection{Hyperparameter Analysis}
\label{app:hyperparameters}
Appendix Table~\ref{tab:ablation_hyperparams} varies the number of retrieved captions $k_{pc}$, HRG neighborhood size $k_{HRG}$, LGCE budget $\tau$, and regularization weight $\lambda$, with all other hyperparameters fixed. The selected configuration is $k_{pc}=32$, $k_{HRG}=5$, $\tau=0.8$, and $\lambda=1$. Average bAcc changes by 0.3 points over $\tau\in[0.7,0.9]$. Equation~\ref{eq:spectral_budget} recomputes the internal rank $m$ for every batch; the sensitivity analysis varies $\tau$ and measures downstream performance rather than the distribution of $m$. The complete sweep uses the 8.6M-unlabeled-image framework-validation setting.
\begin{table}[!htbp]
  \centering
  \setlength{\tabcolsep}{6.87pt}
  \begin{tabular}{lcccc}
    \toprule
    H.p. & Value & SkinCancer & PatchCamelyon & Avg. \\ \midrule
    $k_{pc}$ & 1 & 52.4 & 60.0 & 56.2 \\
    & 2 & 55.6 & 64.8 & 60.2 \\
    & 4 & 58.9 & 69.3 & 64.1 \\
    & 8 & 64.2 & 71.6 & 67.9 \\
    & 16 & \textbf{68.3} & 68.7 & 68.5 \\
    & \textbf{32} & 66.8 & \textbf{72.7} & \textbf{69.8} \\ \midrule
    $k_{\text{HRG}}$ & 1 & 65.4 & 66.0 & 65.7 \\
    & 3 & \textbf{67.2} & 69.3 & 68.3 \\
    & \textbf{5} & 66.8 & \textbf{72.7} & \textbf{69.8} \\
    & 7 & 64.4 & 71.3 & 67.9 \\
    & 9 & 59.7 & 71.6 & 65.7 \\ \midrule
    $\tau$ & 1.0 & 61.9 & 70.9 & 66.4 \\
    & 0.9 & 66.6 & 72.3 & 69.5 \\
    & \textbf{0.8} & 66.8 & \textbf{72.7} & \textbf{69.8} \\
    & 0.7 & \textbf{67.7} & 71.4 & 69.6 \\
    & 0.6 & 63.1 & 70.1 & 66.6 \\ \midrule
    $\lambda$ & 0.0 & 63.8 & 68.5 & 66.2 \\
    & 0.5 & 65.9 & 71.3 & 68.6 \\
    & \textbf{1.0} & \textbf{66.8} & \textbf{72.7} & \textbf{69.8} \\
    & 2.0 & 63.3 & 69.5 & 66.4 \\ \bottomrule
  \end{tabular}
  \caption{Analysis on hyperparameters $k_{pc}$, $k_{HRG}$, $\tau$, and $\lambda$, in bAcc\%.}
  \label{tab:ablation_hyperparams}
\end{table}

\newpage
\subsection{WSI-Level Zero-Shot Results}
\label{app:wsi}

Appendix Table~\ref{tab:supp_scaling_wsi} adds KEEP to the WSI results in Table~\ref{tab:scaling_wsi} of the main text.

\begin{table}[!htbp]
  \centering
  \setlength{\tabcolsep}{3.07pt}
  \renewcommand{\arraystretch}{1.63}
  \begin{tabular}{lcccccc}
    \toprule
    Model & COAD & RCC & BRCA & LUNG & BRACS & Avg. \\
    \midrule
    \multicolumn{7}{l}{\textit{CLIP/ViT-B models}} \\
    PLIP & 63.9 & 69.8 & 39.3 & \textbf{65.0} & 32.5 & 54.1 \\
    Quilt & 50.6 & 37.6 & 57.7 & 59.9 & 33.4 & 47.8 \\
    KEP & 48.2 & 72.2 & 34.6 & 56.9 & 38.0 & 50.0 \\
    CONCH & 42.7 & 48.7 & 63.7 & 54.9 & 27.7 & 47.5 \\
    \rowcolor{lightskyblue} Placonic-B & \textbf{67.4} & \textbf{79.2} & \textbf{47.3} & 60.0 & \textbf{38.6} & \textbf{58.5} \\
    \midrule
    \multicolumn{7}{l}{\textit{CLIP/ViT-L models}} \\
    PathGen-L & 56.6 & 80.0 & 69.6 & 83.2 & 31.3 & 64.1 \\
    KEEP & 51.9 & 92.2 & 45.9 & 85.7 & \textbf{36.8} & 62.5 \\
    MUSK & 49.8 & \textbf{96.5} & 63.3 & \textbf{91.1} & 33.7 & 66.9 \\
    \rowcolor{lightskyblue} Placonic-L & \textbf{66.1} & 90.3 & \textbf{69.7} & 86.8 & 34.9 & \textbf{69.6} \\
    \midrule
    \multicolumn{7}{l}{\textit{\color{graytext}Substantially larger models}} \\
    \color{graytext}Concept & \color{graytext}73.5 & \color{graytext}71.9 & \color{graytext}70.7 & \color{graytext}75.3 & \color{graytext}27.7 & \color{graytext}63.8 \\
    \color{graytext}CPath & \color{graytext}73.0 & \color{graytext}82.9 & \color{graytext}65.2 & \color{graytext}90.1 & \color{graytext}30.1 & \color{graytext}68.3 \\
    \bottomrule
  \end{tabular}
  \caption{WSI-level zero-shot bAcc (\%) for Placonic and published pathology CLIP models. COAD, RCC, BRCA, and LUNG are TCGA-derived in-domain tasks; BRACS is OOD. Group best results are \textbf{bold}.}
  \label{tab:supp_scaling_wsi}
\end{table}